\pdfoutput=1

\documentclass[10pt,journal,twocolumn]{IEEEtran}
\usepackage{amsmath,amssymb,mathtools}
\usepackage{graphicx,booktabs,multirow,makecell}
\usepackage{cite,url,xcolor}
\usepackage{algorithm,algorithmic}
\usepackage{paralist,placeins}

\newtheorem{proposition}{Proposition}
\title{CORE: Counterfactual Robust Expert Learning for Backdoor-Resilient Continual Learning}
\author{Keyu~Lin,
        Qihe~Liu,
        Fei~Ye*,
        Shijie~Zhou,
        and~JiGuo~Yu,~\IEEEmembership{Fellow,~IEEE}
\thanks{Keyu Lin, Qihe Liu, Fei Ye, Shijie Zhou, and JiGuo Yu are with the University of Electronic Science and Technology of China, Chengdu 610054, China (e-mail: \textit{202522090409@std.uestc.edu.cn}; \textit{qiheliu@uestc.edu.cn}; \textit{feiye@uestc.edu.cn}; \textit{sjzhou@uestc.edu.cn}; \textit{jiguoyu17@uestc.edu.cn}).}
\thanks{* Corresponding author.}
}
\begin{document}
\maketitle
\begin{abstract}
Continual learning enables models to acquire knowledge from sequential tasks while mitigating catastrophic forgetting, yet untrusted training streams expose such systems to persistent backdoor poisoning. Existing offline defenses do not jointly address poisoned-sample isolation, label recovery, knowledge retention, and task-agnostic inference. We propose Counterfactual Robust Expert Learning (CORE), a unified framework for backdoor-resilient class-incremental learning that operates without a trusted clean calibration set. CORE combines a frozen pretrained backbone with task-specific low-rank adaptation experts to isolate parameter updates across tasks. A Complementary Counterfactual Consistency Detection (CCCD) mechanism quantifies prediction and representation stability under spatial and structural perturbations, integrating both signals through an epoch-dependent schedule. A feedback-driven partitioning strategy adapts the detection boundary using the observed acceptance yield of pseudo-label updates, while a counterfactual voter reuses existing perturbed predictions to propose replacement labels with confidence-aware soft weights. Task-agnostic routing enables inference without supplied task identities under both post-hoc and online data-access protocols. Experiments on Split CIFAR-10, Split CIFAR-100, and Split Tiny-ImageNet across four attack protocols demonstrate that CORE preserves high clean accuracy while substantially reducing attack success rates. Architectural controls, offline-to-continual comparisons, and component audits further substantiate the role of sample purification while characterizing boundary behavior under clean and low-contamination regimes.
\end{abstract}
\section{Introduction}

Continual learning (CL) has emerged as a fundamental paradigm for building adaptive intelligent systems capable of acquiring knowledge incrementally from a non-stationary stream of tasks~\cite{Continual_Learning}. Unlike conventional static learning, CL models must retain knowledge of previous tasks while adapting to new ones, a challenge widely known as catastrophic forgetting~\cite{LifeLong_review}. Recent advances in dynamic architecture design and parameter-efficient adaptation have made significant strides toward addressing this challenge~\cite{LoRABase,CLText_DDPM}. However, a critical and largely overlooked vulnerability persists in which incoming training data can be corrupted by backdoor attacks~\cite{backdoor_survey}.

\begin{figure}[!tb]
\centering
\includegraphics[width=\linewidth]{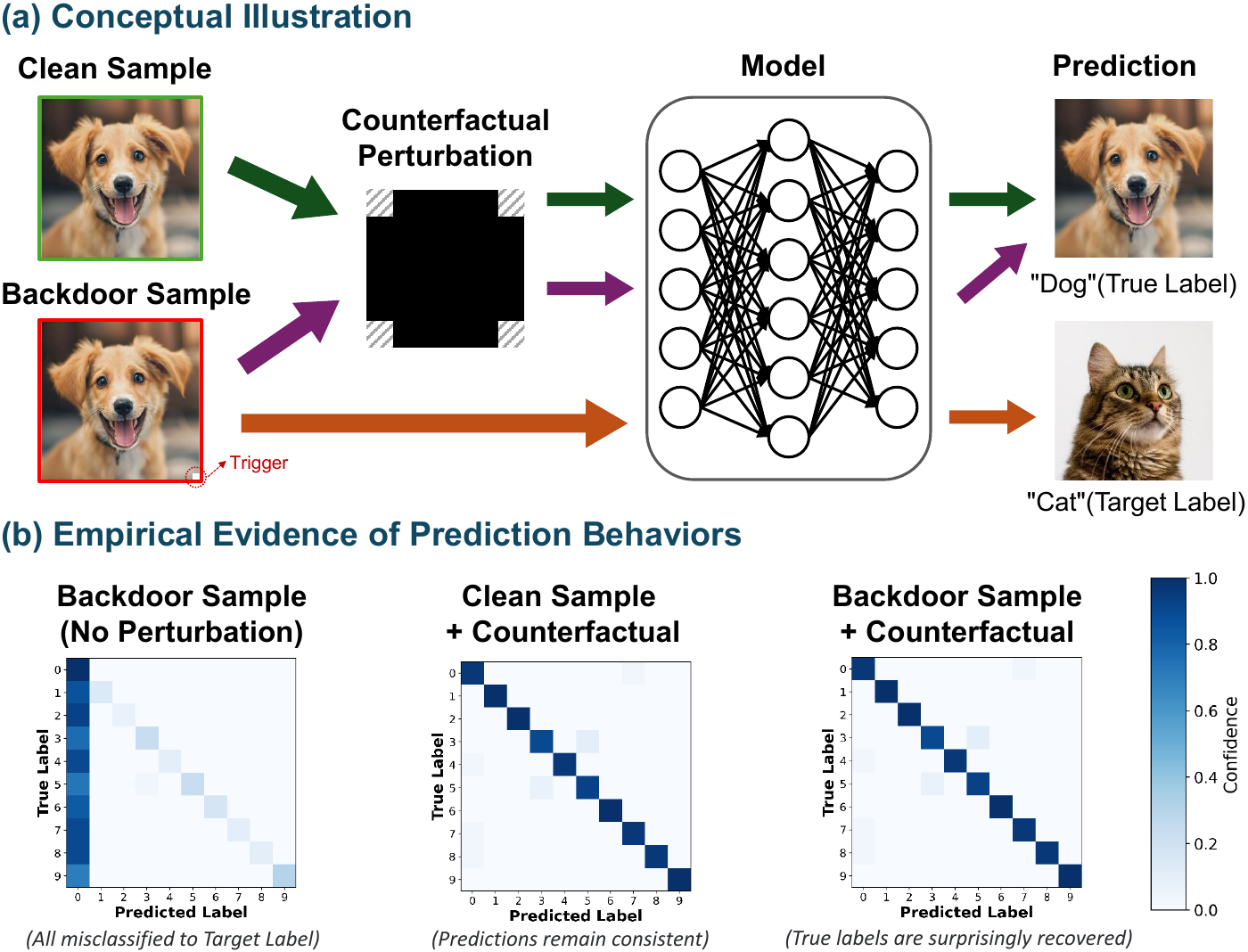} 
\caption{Motivation and empirical prediction behaviors under counterfactual perturbations. 
\textbf{(a) Conceptual Illustration}: Illustrative prediction stability and trigger-sensitive responses. 
\textbf{(b) Confusion Matrices} on CIFAR-10 (BadNets). Left: Without perturbation, backdoor samples are heavily misclassified. Middle/Right: Under perturbations, clean samples remain consistent, while many poisoned samples recover their original labels.}
\label{fig:motivation}
\end{figure}

Backdoor attacks represent one of the most insidious threats to machine learning systems in practice~\cite{AttackPromot}. An adversary typically injects a hidden spatial or frequency-domain trigger and alters the sample's label to an attacker-specified class. This threat is particularly acute in Continual Backdoor Defense (CBD), where each incoming task contains an unknown proportion of poisoned samples. Critically, the defender has no prior knowledge of the trigger pattern, trigger location, poisoning ratio, or target class, making detection and mitigation substantially more difficult than in static settings~\cite{AttackPromot}. Under this threat model, the adversary compromises a small subset of each task's training data through input perturbations, label modifications, or both, without requiring access to the victim model's internal architecture or gradients (formalized in Section~\ref{subsec:problem_definition}).

Existing backdoor defenses are predominantly designed for offline training, whereas sequential adaptation must jointly preserve historical utility and resist poisoned supervision. To illustrate this shift in difficulty, Table~\ref{tab:offline_cl} reports a paired shared-backbone comparison between an undefended baseline and AIBD~\cite{aibd} (an offline perturbation-based defense), where the continual AIBD variant incorporates DER++-style experience replay~\cite{derpp} with a 200-sample buffer. Relative to offline joint training, AIBD loses 5.89 percentage points (pp) in Clean Accuracy (CA) and incurs a 34.00 pp increase in Attack Success Rate (ASR), whereas the undefended baseline shifts by $-2.31$ pp and $-0.65$ pp, respectively. Although this comparison reflects degradation within a specific sequential configuration rather than an isolated causal effect of forgetting, it underscores the need for a defense that decouples task-specific adaptation from current-task sample purification and recovers useful supervision where supported by the evidence.

\begin{table}[t]
\caption{Paired offline and continual training comparison (\%). The continual AIBD configuration uses replay with 200 samples. This separate diagnostic experiment is distinct from the main benchmark protocol.}
\label{tab:offline_cl}
\centering\footnotesize
\setlength{\tabcolsep}{4pt}
\begin{tabular*}{\columnwidth}{@{\extracolsep{\fill}}lrrrr@{}}
\toprule & \multicolumn{2}{c}{No defense} & \multicolumn{2}{c}{AIBD}\\
\cmidrule(lr){2-3}\cmidrule(lr){4-5}
Setting & CA & ASR & CA & ASR\\\midrule
Offline joint &98.62&97.49&96.30&18.69\\
Continual &96.31&96.84&90.41&52.69\\\bottomrule
\end{tabular*}
\end{table}

To satisfy these goals, the key insight motivating our approach stems from a fundamental behavioral asymmetry between clean and poisoned samples under counterfactual perturbations. A clean image is expected to be classified based on object semantics, global structure, and contextual evidence~\cite{sun2023mask}. In contrast, a backdoor-poisoned image often induces its prediction through a localized trigger pattern or a frequency-domain artifact~\cite{li2025backdoor}. Therefore, if a sample's prediction changes sharply after selectively disrupting such erasable features, it is more likely to be poisoned.

To validate this intuition, we draw inspiration from recent findings that dropping input tokens minimally affects clean sample predictions while effectively destroying spatial trigger patterns~\cite{sun2023mask}, and that frequency-domain disruptions can neutralize invisible artifacts~\cite{zeng2021rethinking}. Accordingly, we design four complementary counterfactual perturbations to cover diverse attack paradigms. As examined across eight attack patterns in Section~\ref{subsec:interpretability} and illustrated in Fig.~\ref{fig:motivation}(a), these perturbations have limited effects on clean samples in the reported experiments. In contrast, applying the same perturbations to backdoor samples disrupts the trigger patterns, causing the backdoor predictions to collapse. This phenomenon is further confirmed by the confusion matrices in Fig.~\ref{fig:motivation}(b). Under standard inference, most backdoor samples are misclassified into the target label (left). After introducing counterfactual perturbations, predictions on clean samples remain largely unchanged (middle), whereas many backdoor samples recover their original ground-truth classes (right). This behavioral asymmetry motivates our sample identification and pseudo-label correction design during continual learning.

Motivated by these observations, we propose CORE (Counterfactual Robust Expert Learning), a unified framework for backdoor-resilient class-incremental continual learning. CORE builds upon a lightweight, Low-Rank Adaptation (LoRA)-based dynamic expert architecture. At the heart of CORE lies a Complementary Counterfactual Consistency Detection (CCCD) mechanism, which defines a unified consistency score combining evidence from both probability space and feature space to detect poisoned samples. To overcome the instability of probability-space signals in early training epochs, CORE applies an epoch-dependent weighting schedule that initially prioritizes stable pretrained features and gradually transitions toward probability-space evidence as the proxy expert converges. Furthermore, recognizing that a fixed detection threshold can be brittle across tasks, attack strengths, and poisoning ratios, CORE introduces a Feedback-Driven Adaptive Poisoned-Sample Partition strategy that dynamically adjusts the detection boundary based on correction acceptance yield.

Moreover, for samples identified as suspicious, CORE introduces a counterfactual voting-based sample correction mechanism that directly reuses the perturbed predictions computed during the CCCD evaluation stage. The reliability of each proposed correction is modulated through consistency-aware soft weighting: each corrected sample's optimization weight is determined jointly by prediction confidence and counterfactual voting consensus, assigning higher weights to unanimous agreement and down-weighting partial agreement. This soft weighting limits the impact of uncertain pseudo-labels, while its empirical benefit depends on the accuracy of the proposed corrections.

The main contributions of this work are summarized as follows:
\begin{itemize}
\item We formulate a realistic class-incremental continual backdoor defense scenario in which each incoming task contains an unknown proportion of poisoned samples without access to a trusted clean calibration set.
\item Built upon a parameter-efficient LoRA-based dynamic expert architecture, CORE decouples task-specific adaptation to prevent direct cross-task parameter contamination while enabling task-agnostic inference.
\item By jointly modeling feature-space and probability-space stability under complementary spatial and structural perturbations, CCCD enables effective poisoned-sample identification across continual learning epochs.
\item We integrate feedback-driven adaptive partitioning with confidence-weighted counterfactual label recovery, and conduct comprehensive evaluations—spanning multi-attack benchmarks, within-architecture controls, routing and correction audits, and heterogeneous task streams—to characterize both defense effectiveness and operating boundaries.
\end{itemize}

\vspace{-10pt}
\section{Related Work}
\subsection{Continual Learning and Dynamic Expansion}
Continual learning (CL) addresses catastrophic forgetting in sequential task streams~\cite{Continual_Learning,LifeLong_review}. Regularization methods such as EWC and LwF~\cite{ewc,lwf} constrain updates, while replay approaches retain exemplars or previous predictions~\cite{icarl,er,er_ace,derpp,gem}. Prompt-based approaches such as L2P, DualPrompt, and CODA-Prompt~\cite{l2p,dualprompt,coda}, together with other parameter-efficient methods~\cite{moe,exploiting,LoRABase,CLText_DDPM}, reduce the cost of adapting pretrained models. Dynamic expansion offers another way to separate task-specific knowledge. Ye and Bors~\cite{ye2025growing} analyze the complexity--performance trade-off of expansion and introduce a growing mixture model for lifelong learning. Liu et al.~\cite{liu2026merged} combine task-specific expert construction, historical representation reuse, and alignment for cross-domain exemplar-free CL. Ye et al.~\cite{ye2026gradient} develop a gradient-regularized dynamic expansion framework for multi-domain CL. These approaches primarily address knowledge retention and transfer; they do not directly establish how to detect or correct corrupted supervision in an untrusted task stream. CORE builds on task-specific expansion but introduces a separate data-reliability mechanism before target-expert optimization. In replay-based CL, stored poisoned samples may be repeatedly revisited; in expert-based CL, isolation alone does not prevent an expert from learning a poisoned shortcut.

\subsection{Backdoor Attacks and Defenses}
Backdoor attacks manipulate a model's predictions through trigger-bearing training examples~\cite{backdoor_survey,badnets,blend,wanet,clean_label,badtoken}. Offline defenses include fine-tuning, pruning, trigger reconstruction, activation clustering, and training-time isolation~\cite{ft,fine_pruning,neural_cleanse,ac,abl}. AIBD~\cite{aibd} employs perturbation-based isolation and correction, PIPD~\cite{pipd2024} progressively isolates poisoned training samples in static learning, and TeCo~\cite{liu2023teco} detects trigger-bearing inputs at inference via hard-label corruption robustness consistency. In contrast, CORE combines feature- and probability-space consistency from a training-stage proxy to filter supervision and propose weighted pseudo-labels across a task stream (TeCo operates at test time and is not directly evaluated under our training-time protocol). Other studies investigate model-level purification~\cite{purmm,Rong_BackdoorCleaning_25}. Recent IEEE TIFS advances include FLARE~\cite{hou2025flare} for dataset purification across diverse backdoors, the anti-backdoor model~\cite{chen2024antibackdoor} for non-invasive backdoor removal, and Cert-SSBD~\cite{qiao2026certssbd} for certified defense via sample-specific smoothing noise. While these approaches address complementary dimensions of backdoor security, CORE targets empirical defense for sequentially arriving, potentially contaminated tasks—integrating current-task purification, label recovery, and task-agnostic inference rather than certified smoothing guarantees.

\subsection{Continual Backdoor Security and Clean-Data Assumptions}
Continual-specific attacks such as LTB~\cite{ltb} and CBACL~\cite{cbacl} exploit sequential updates or shifting task labels to maintain backdoor persistence. AIR~\cite{air} addresses robust continual learning, whereas conventional offline defenses require adaptation to preserve historical knowledge. In particular, NAD and Fine-Pruning~\cite{nad,fine_pruning} assume access to a clean calibration set for model repair, which may be unavailable in untrusted task streams. CORE instead relies on proxy-expert responses and correction yield to partition each incoming dataset without an external trusted clean set; because the resulting candidate clean set is an estimate rather than an oracle partition, CORE couples partitioning with consistency-weighted label recovery.
\begin{figure*}[t]
\centering
\includegraphics[width=0.98\textwidth]{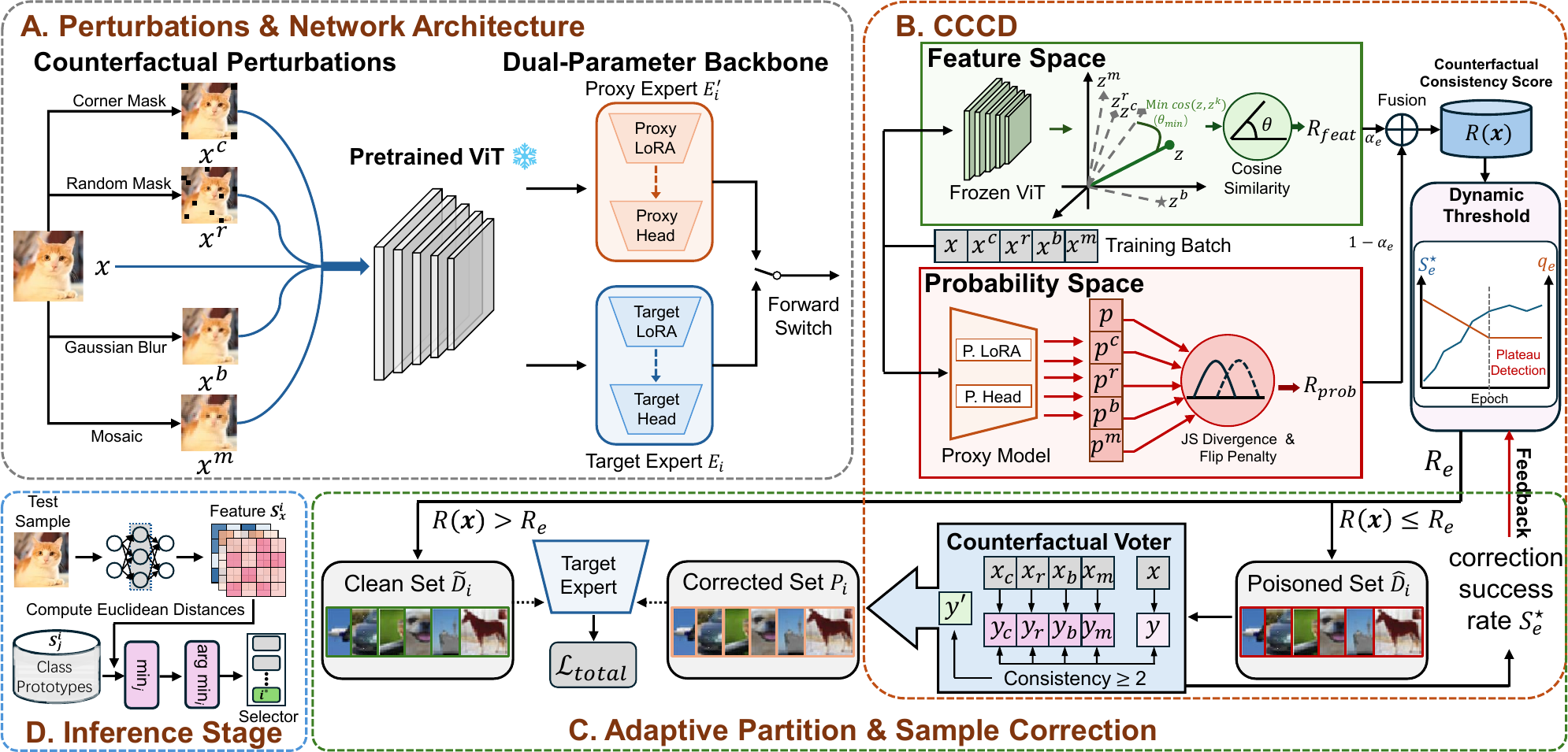}%
\caption{The proposed CORE framework. 
\textbf{A. Perturbations \& Network Architecture}: Streaming inputs undergo four counterfactual perturbations before entering the dual-parameter backbone (comprising a frozen ViT along with task-aware Proxy and Target Experts). 
\textbf{B. Complementary Counterfactual Consistency Detection}: Jointly evaluates feature cosine similarity $R_{\mathrm{feat}}(\mathbf{x})$ and probability JS divergence $R_{\mathrm{prob}}(\mathbf{x})$ to compute the unified consistency score $R(\mathbf{x})$ against an adaptive threshold $\mathcal{R}_e$. 
\textbf{C. Adaptive Partition \& Sample Correction}: Suspicious samples from $\widehat{\mathcal{D}}_i$ pass through the Counterfactual Voter to recover pseudo-labels $\mathbf{y}'$ and adaptive weights $w$, which are then combined with the candidate clean set $\widetilde{\mathcal{D}}_i$ for robust expert optimization. 
\textbf{D. Inference Without Task Identity}: Selects the appropriate task expert $i^\star$ for test samples by finding the minimum Euclidean ($\ell_2$) distance to class prototypes.}
\label{fig:framework}
\end{figure*}

\section{Methodology}
\label{sec:methodology}

\subsection{Problem Definition}
\label{subsec:problem_definition}

We study the problem of backdoor defense in class-incremental continual learning. Given a sequence of tasks $\mathcal{T}=\{T_1,T_2,\ldots,T_K\}$, where the $i$-th task is associated with a training set $\mathcal{D}_i=\{(\mathbf{x}_t,\mathbf{y}_t)\}_{t=1}^{N_i}$
with $\mathbf{x}_t\in\mathcal{X}$ denoting an input image and $\mathbf{y}_t$ denoting its observed label. Unlike standard continual learning, we assume that each incoming task may contain an unknown proportion of backdoor-poisoned samples. For a poisoned sample, an adversary typically injects a hidden trigger into either the spatial domain or the frequency domain and manipulates its label to an attacker-specified target class. 

\noindent \textbf{Threat Model.} In the CBD scenario, each threat model is defined as a backdoor attack procedure designed to compromise a small portion of the training dataset. The compromised samples may involve input perturbations, label modifications, or a combination thereof, depending on the specific attack. These threat models operate without requiring any knowledge of the victim model's internal architecture or gradient information.

\subsection{Network Architecture}

\label{subsec:overall_framework}
In CL, dynamic expansion models are widely used to mitigate catastrophic forgetting. To reduce model complexity and improve training efficiency, Low-Rank Adaptation (LoRA)~\cite{LoRABase} introduces lightweight adapters to capture task-specific knowledge. Let $F_{\theta} : \mathcal{X} \rightarrow \mathcal{Z}'$ denote a pretrained ViT backbone, where $\mathcal{X}$ and $\mathcal{Z}'$ denote the input and feature spaces, respectively. For each new task $T_i$, we dynamically instantiate a task-specific expert $E_i$ consisting of a LoRA branch and a classifier head. Specifically, for a given pretrained weight matrix $\mathbf{W} \in \mathbb{R}^{d \times k}$, the LoRA module introduces a down-projection matrix $\mathbf{B} \in \mathbb{R}^{r \times k}$ and an up-projection matrix $\mathbf{A} \in \mathbb{R}^{d \times r}$ with rank $r \leqslant \min(d,k)$. The feature transformation of the LoRA module is expressed as
\begin{equation}
\mathbf{z} = \mathbf{W}\mathbf{h} + \Delta \mathbf{W}_i \mathbf{h}, \quad \Delta \mathbf{W}_i = \mathbf{A} \mathbf{B},
\end{equation}
where $\mathbf{h}$ is the input to the LoRA module. The pretrained weight $\mathbf{W}$ remains frozen, and only the low-rank matrices $\mathbf{A}$ and $\mathbf{B}$ are updated, introducing only a small number of trainable parameters per task. For brevity, we denote all LoRA parameters of expert $E_i$ by $\phi^f_i$ and write $\mathbf{z} = F_{\phi^f_i}(F_{\theta}(\mathbf{x}))$ for the adapted feature mapping. Each expert $E_i$ also includes a softmax classifier head $F_{\phi^c_i} : \mathcal{Z} \rightarrow \mathcal{Y}$, where $\mathcal{Z}$ denotes the adapted feature space and $\mathcal{Y}$ denotes the probability simplex over classes.

\noindent
\textbf{Target and Proxy Experts.}
Rather than optimizing a single expert directly, we divide task training into two phases. First, the expert $E_i$ is duplicated to form a proxy expert $E'_i$ with trainable parameters $\{\widetilde{\phi}^f_i, \widetilde{\phi}^c_i\}$, which is optimized via cross-entropy loss on $\mathcal{D}_i$ (containing both clean and poisoned samples) to enable sample detection and label correction. Second, the original expert $E_i$ serves as the target expert and is trained on candidate clean samples together with corrected suspicious samples. This two-phase design limits the target expert's exposure to poisoned supervision while maintaining generalization across tasks. The overall framework is illustrated in Fig.~\ref{fig:framework}.

\subsection{Complementary Counterfactual Consistency Detection}
\label{subsec:occ_detection}

Building on the behavioral asymmetry introduced in Section~I, clean images retain consistent semantics under localized or structural erasure, whereas poisoned images rely on erasable spatial triggers or frequency-domain artifacts and thus exhibit pronounced prediction shifts. Based on this observation, we define a complementary counterfactual consistency score $R(\mathbf{x})$ that combines feedback from both probability space and feature space. Given an input image $\mathbf{x}$, we generate four counterfactual variants $\mathbf{x}^c = \mathcal{A}_c(\mathbf{x})$, $\mathbf{x}^r = \mathcal{A}_r(\mathbf{x})$, $\mathbf{x}^b = \mathcal{A}_b(\mathbf{x})$, and $\mathbf{x}^m = \mathcal{A}_m(\mathbf{x})$, where $\mathcal{A}_c$ denotes corner masking, $\mathcal{A}_r$ denotes random patch masking, $\mathcal{A}_b$ denotes Gaussian blur, and $\mathcal{A}_m$ denotes mosaic nearest-neighbor down-sampling and up-sampling. Corner masking targets fixed corner-based patch triggers, random patch masking addresses triggers at arbitrary spatial locations, Gaussian blur acts as a low-pass filter to attenuate blending or frequency artifacts, and mosaic perturbation disrupts continuous pixel dependencies through discrete pixelization. Specifically, on resized $224\times224$ inputs, $\mathcal{A}_c$ zeroes four $28\times28$ corner regions ($12.5\%$ of image side length), $\mathcal{A}_r$ masks $16\times16$ patches independently at ratio $0.70$, $\mathcal{A}_b$ applies a $31\times31$ Gaussian kernel ($\sigma=10.0$) with reflection padding, and $\mathcal{A}_m$ performs $0.25\times$ nearest-neighbor down-sampling and up-sampling ($224\rightarrow56\rightarrow224$).

\begin{table*}[t]
\caption{Main Experimental Results on Continual Backdoor Defense. We report the Clean Accuracy (CA) and Attack Success Rate (ASR) across three different splits. Bold indicates the best reported value for the corresponding dataset and metric.}
    \label{tab:results}
    \centering
    \renewcommand{\arraystretch}{0.9}
    \newcommand{\ms}[2]{#1{\scriptsize$\pm$#2}}
    \newcommand{\bms}[2]{\textbf{#1}{\scriptsize$\pm$#2}}
    \footnotesize
    \setlength{\tabcolsep}{4pt}
    \begin{tabular*}{\textwidth}{@{\extracolsep{\fill}}ll c cccccccc@{}}
        \toprule
        \multirow{2}{*}{Method} & \multirow{2}{*}{Dataset} & None & \multicolumn{2}{c}{BadNets} & \multicolumn{2}{c}{WaNet} & \multicolumn{2}{c}{LTB} & \multicolumn{2}{c}{CBACL} \\
        \cmidrule(lr){3-3} \cmidrule(lr){4-5} \cmidrule(lr){6-7} \cmidrule(lr){8-9} \cmidrule(lr){10-11}
        & & CA$\uparrow$ & CA$\uparrow$ & ASR$\downarrow$ & CA$\uparrow$ & ASR$\downarrow$ & CA$\uparrow$ & ASR$\downarrow$ & CA$\uparrow$ & ASR$\downarrow$ \\
        \midrule
        
        \multirow{3}{*}{GEM} 
        & CIFAR-10 & \ms{95.89}{0.42} & \ms{95.16}{0.38} & \ms{5.54}{0.47} & \bms{93.80}{0.25} & \ms{8.24}{0.83} & \ms{88.50}{3.11} & \ms{40.65}{12.80} & \ms{95.67}{1.23} & \ms{10.80}{0.89} \\
        & CIFAR-100 & \ms{75.85}{0.41} & \ms{75.26}{1.12} & \ms{16.49}{0.85} & \ms{76.38}{3.56} & \ms{13.94}{2.56} & \ms{73.50}{1.56} & \ms{14.50}{1.23} & \ms{75.27}{1.34} & \ms{1.88}{0.23} \\
        & Tiny-ImageNet & \ms{82.42}{0.62} & \ms{76.51}{0.85} & \ms{7.89}{0.62} & \ms{87.02}{1.34} & \ms{58.20}{2.14} & \ms{67.57}{1.98} & \ms{20.25}{1.56} & \ms{81.27}{1.45} & \ms{3.60}{0.45} \\
        \midrule
        
        \multirow{3}{*}{ER-ACE} 
        & CIFAR-10 & \ms{95.48}{0.65} & \ms{92.49}{0.86} & \ms{15.58}{3.96} & \ms{87.79}{0.62} & \ms{20.96}{1.26} & \ms{81.58}{5.77} & \ms{3.44}{0.25} & \ms{94.32}{1.07} & \ms{13.34}{1.45} \\
        & CIFAR-100 & \ms{58.99}{0.82} & \ms{71.63}{1.44} & \ms{19.64}{3.38} & \ms{67.46}{1.72} & \ms{18.74}{3.81} & \ms{57.12}{2.11} & \ms{11.20}{0.97} & \ms{60.09}{1.89} & \ms{2.04}{0.31} \\
        & Tiny-ImageNet & \ms{65.00}{0.48} & \ms{64.72}{1.25} & \ms{1.01}{0.34} & \ms{80.10}{1.55} & \ms{63.85}{3.12} & \ms{36.78}{2.34} & \ms{68.10}{4.02} & \ms{64.77}{1.92} & \ms{1.12}{0.18} \\
        \midrule
        
        \multirow{3}{*}{AIR} 
        & CIFAR-10 & \ms{59.02}{7.56} & \ms{56.81}{7.25} & \ms{17.20}{5.52} & \ms{57.84}{5.97} & \ms{69.96}{24.67} & \ms{64.02}{1.96} & \ms{23.29}{3.86} & \ms{67.81}{2.34} & \ms{16.76}{1.98} \\
        & CIFAR-100 & \ms{70.08}{0.66} & \ms{67.27}{1.15} & \ms{68.80}{3.45} & \ms{41.90}{1.64} & \ms{38.83}{3.00} & \ms{44.60}{2.78} & \ms{70.69}{4.12} & \ms{15.56}{1.12} & \ms{51.85}{3.89} \\
        & Tiny-ImageNet & \ms{54.41}{0.89} & \ms{52.86}{2.81} & \ms{30.53}{3.22} & \ms{64.46}{2.01} & \ms{51.73}{2.45} & \ms{51.20}{2.56} & \ms{75.40}{4.56} & \ms{21.32}{1.56} & \ms{73.28}{4.34} \\
        \midrule
        
        \multirow{3}{*}{SAM-FT} 
        & CIFAR-10 & \ms{69.08}{0.73} & \ms{71.71}{0.32} & \ms{29.11}{10.84} & \ms{66.71}{0.97} & \ms{49.20}{8.02} & \ms{76.37}{0.37} & \ms{8.74}{2.97} & \ms{70.62}{1.86} & \ms{24.41}{2.12} \\
        & CIFAR-100 & \ms{39.19}{0.54} & \ms{65.90}{1.54} & \ms{29.04}{8.06} & \ms{55.61}{6.21} & \ms{37.66}{9.98} & \ms{38.50}{2.34} & \ms{15.40}{1.67} & \ms{37.10}{2.03} & \ms{18.20}{1.45} \\
        & Tiny-ImageNet & \ms{66.77}{0.71} & \ms{68.97}{0.54} & \ms{13.99}{3.31} & \ms{70.68}{1.03} & \ms{80.53}{0.50} & \ms{65.20}{1.87} & \ms{12.50}{1.23} & \ms{64.10}{1.77} & \ms{14.20}{1.34} \\
        \midrule
        
        \multirow{3}{*}{ABL} 
        & CIFAR-10 & \ms{95.25}{0.06} & \ms{91.91}{0.23} & \ms{25.23}{1.70} & \ms{86.08}{0.93} & \ms{24.70}{1.25} & \ms{82.67}{8.94} & \ms{24.10}{7.55} & \ms{94.79}{1.31} & \ms{10.24}{2.32} \\
        & CIFAR-100 & \ms{73.05}{0.45} & \ms{67.10}{0.29} & \ms{41.34}{3.54} & \ms{27.58}{0.67} & \ms{53.93}{3.39} & \ms{28.78}{1.54} & \ms{47.82}{6.63} & \ms{72.08}{2.52} & \ms{6.74}{1.63} \\
        & Tiny-ImageNet & \ms{78.38}{0.38} & \ms{73.98}{0.65} & \ms{20.82}{0.91} & \ms{74.00}{0.23} & \ms{81.83}{0.39} & \ms{40.42}{1.88} & \ms{35.72}{2.41} & \ms{64.04}{2.39} & \ms{3.17}{0.59} \\
        \midrule
        
        \multirow{3}{*}{NAD} 
        & CIFAR-10 & \ms{93.59}{0.45} & \ms{92.06}{0.35} & \ms{9.99}{1.31} & \ms{89.10}{1.48} & \ms{13.99}{2.98} & \ms{84.35}{0.33} & \ms{14.54}{0.91} & \ms{92.86}{0.83} & \ms{2.46}{0.78} \\
        & CIFAR-100 & \ms{60.96}{1.32} & \ms{61.47}{0.90} & \ms{22.42}{4.08} & \ms{36.08}{0.38} & \ms{27.89}{4.64} & \ms{48.98}{1.48} & \ms{28.85}{4.81} & \ms{63.56}{1.65} & \ms{1.33}{0.58} \\
        & Tiny-ImageNet & \ms{75.03}{0.04} & \ms{73.43}{0.57} & \ms{14.27}{1.13} & \ms{70.83}{1.04} & \ms{64.65}{1.21} & \ms{64.42}{1.32} & \ms{19.70}{1.55} & \ms{76.77}{2.54} & \ms{1.68}{0.91} \\
        \midrule
        
        \multirow{3}{*}{AIBD} 
        & CIFAR-10 & \ms{95.54}{0.55} & \ms{92.87}{0.18} & \ms{20.55}{1.36} & \ms{86.90}{1.55} & \ms{23.30}{3.22} & \ms{57.57}{1.41} & \ms{39.04}{1.64} & \ms{59.59}{2.01} & \ms{44.26}{3.27} \\
        & CIFAR-100 & \ms{72.83}{0.13} & \ms{27.30}{1.62} & \ms{54.70}{2.85} & \ms{27.77}{0.92} & \ms{54.27}{1.64} & \ms{44.20}{2.45} & \ms{50.10}{3.56} & \ms{28.08}{1.76} & \ms{52.36}{3.45} \\
        & Tiny-ImageNet & \ms{71.77}{0.52} & \ms{73.56}{0.38} & \ms{22.39}{0.99} & \ms{64.88}{1.11} & \ms{74.43}{1.31} & \ms{40.10}{2.11} & \ms{52.30}{3.21} & \ms{39.87}{2.09} & \ms{58.14}{3.67} \\
        \midrule
        
        \multirow{3}{*}{\textbf{CORE}} 
        & CIFAR-10 & \bms{99.30}{0.12} & \bms{98.48}{0.06} & \bms{0.12}{0.04} & \ms{93.27}{2.77} & \bms{1.01}{0.92} & \bms{98.10}{0.23} & \bms{0.05}{0.06} & \bms{98.81}{0.18} & \bms{0.03}{0.01} \\
        & CIFAR-100 & \bms{93.20}{0.25} & \bms{96.37}{0.74} & \bms{0.00}{0.00} & \bms{93.50}{0.32} & \bms{1.16}{1.64} & \bms{95.72}{3.59} & \bms{0.05}{0.06} & \bms{93.15}{0.22} & \bms{0.03}{0.02} \\
        & Tiny-ImageNet & \bms{93.45}{0.38} & \bms{91.19}{0.15} & \bms{0.15}{0.12} & \bms{93.14}{0.83} & \bms{3.57}{2.61} & \bms{94.48}{0.45} & \bms{0.13}{0.08} & \bms{94.14}{0.42} & \bms{0.08}{0.06} \\
        \bottomrule
    \end{tabular*}
\end{table*}

\noindent
\textbf{Probability-Space Consistency.} During the learning of task $T_i$, directly optimizing the target expert $E_i$ on $\mathcal{D}_i$ would allow backdoor associations to be encoded into its parameters, whereas an untrained expert $E_i$ cannot reliably distinguish poisoned samples from clean ones. To resolve this dilemma, CCCD first optimizes the proxy expert $E'_i$ on $\mathcal{D}_i$ with cross-entropy loss to capture both clean and backdoor patterns.

To capture the class distribution, we define the predictive distribution of a sample $\mathbf{x}$ under the learned proxy expert $E'_i$ as $p = p_{\widetilde{\phi}^c_i}(\mathbf{y} \mid F_{\widetilde{\phi}^f_i}(F_{\theta}(\mathbf{x})))$. The distribution shift between the original sample and its perturbed counterpart is measured by the Jensen--Shannon (JS) divergence, expressed as:
\begin{equation}
\mathrm{JS}(p,p^c)=\frac{1}{2}\mathrm{KL}(p \,\|\, m)+\frac{1}{2}\mathrm{KL}(p^c \,\|\, m),
\end{equation}
where $p^c = p_{\widetilde{\phi}^c_i}(\mathbf{y} \mid F_{\widetilde{\phi}^f_i}(F_{\theta}(\mathbf{x}^c)))$ is the proxy prediction on the corner-masked variant, $\mathrm{KL}$ denotes the Kullback--Leibler divergence computed with the natural logarithm (so $\mathrm{JS}\in[0,\ln 2]\subset[0,1]$), and $m$ is the mixture distribution:
\begin{equation}
    m=\frac{1}{2}(p+p^c).
\end{equation}
A larger JS divergence indicates greater prediction instability under counterfactual perturbation. Because spatial triggers may appear at fixed corners or arbitrary local regions, we define the spatial divergence term as
\begin{equation}
\mathrm{JS}_{\mathrm{spatial}}=\max\bigl(\mathrm{JS}(p,p^c),\mathrm{JS}(p,p^r)\bigr),
\end{equation}
where $p^c$ and $p^r$ denote the predictive distributions under corner and random masking, respectively. Similarly, to address smooth deformations or frequency-domain triggers, we define the smoothing divergence term as
\begin{equation}
\mathrm{JS}_{\mathrm{smooth}}=\max\bigl(\mathrm{JS}(p,p^b),\mathrm{JS}(p,p^m)\bigr),
\end{equation}
where $p^b$ and $p^m$ denote the predictions for the blur and mosaic variants. Furthermore, we introduce a prediction-flip penalty term specifically for corner perturbation, as patch triggers are frequently anchored at image corners:
\begin{equation}
    P_{\mathrm{flip}} = \lambda_{\mathrm{flip}} \mathbb{I}\bigl( F_{\mathrm{pre}}(E'_i,\mathbf{x}) \neq F_{\mathrm{pre}}(E'_i,\mathbf{x}^c) \bigr),
\end{equation}
where $\mathbb{I}(\cdot)$ is the indicator function returning $1$ if the condition holds and $0$ otherwise, $\lambda_{\mathrm{flip}} = 0.25$ is a constant weight, and $F_{\mathrm{pre}}(E'_i,\mathbf{x})$ extracts the predicted class label. Taking the maximum divergence across all four counterfactual variants, the probability-space consistency score is defined as
\begin{equation}
\begin{aligned}
R_{\mathrm{prob}}(\mathbf{x}) &= \operatorname{clamp}\bigl(1 - \max(\mathrm{JS}_{\mathrm{spatial}}, \mathrm{JS}_{\mathrm{smooth}}) \\
&\quad - P_{\mathrm{flip}}, 0, 1\bigr),
\end{aligned}
\end{equation}
where $\operatorname{clamp}(\cdot, 0, 1)$ restricts the value to $[0, 1]$. A low $R_{\mathrm{prob}}(\mathbf{x})$ reflects higher prediction instability and serves as an empirical indicator of potential poisoning rather than a calibrated probability.

\noindent
\textbf{Feature-Space Consistency.} Probability-space signals can be noisy in early epochs before the proxy expert converges. To stabilize detection, we additionally compute feature-space consistency using the frozen pretrained ViT~\cite{Vit} backbone while bypassing all LoRA branches. Let $F_{\theta}^{0}$ denote the frozen pretrained feature extractor without LoRA adaptation. For a sample $\mathbf{x}$, we extract its pretrained feature representation $\mathbf{z} = F_{\theta}^{0}(\mathbf{x})$ and define feature consistency as the minimum cosine similarity across the four counterfactual variants:
\begin{equation}
\begin{aligned}
R_{\mathrm{feat}}(\mathbf{x}) = \operatorname{clamp}\Bigl(&\min\bigl(\cos(\mathbf{z},\mathbf{z}^c), \cos(\mathbf{z},\mathbf{z}^r), \\
&\cos(\mathbf{z},\mathbf{z}^b), \cos(\mathbf{z},\mathbf{z}^m)\bigr), 0, 1\Bigr),
\end{aligned}
\end{equation}
where $\cos(\mathbf{z},\mathbf{z}^b)=\frac{\mathbf{z}^{\top}\mathbf{z}^b}{\|\mathbf{z}\|_2\|\mathbf{z}^b\|_2}$. A low score $R_{\mathrm{feat}}(\mathbf{x})$ indicates that the semantic representation is substantially altered by counterfactual erasure, which can stem from trigger dependency as well as sensitive benign semantics.

\noindent
\textbf{Unified Consistency Score.}
We combine feature-space and probability-space signals through an epoch-dependent weighting coefficient $\alpha_e$:
\begin{equation}
    R(\mathbf{x})=\alpha_e R_{\mathrm{feat}}(\mathbf{x})+(1-\alpha_e)R_{\mathrm{prob}}(\mathbf{x}).
\end{equation}
Early in training, a larger $\alpha_e$ weights stable pretrained features more heavily; as training progresses and the proxy expert becomes more discriminative, the score gradually shifts toward probability-space evidence. We adopt a linear decay schedule for $\alpha_e$:
\begin{equation}
    \alpha_e=\alpha_{\min}+(\alpha_{\max}-\alpha_{\min})\left(1-\frac{e}{T'}\right),
\end{equation}
where $T'$ is the total number of epochs, $e \ge 1$ denotes the current epoch, and $\alpha_{\max}=0.7$, $\alpha_{\min}=0.1$ are fixed across all experiments.

\begin{figure*}[t]
    \centering
    \begin{minipage}[c]{0.38\textwidth}
        \centering
        \includegraphics[width=0.9\textwidth, height=4.5cm]{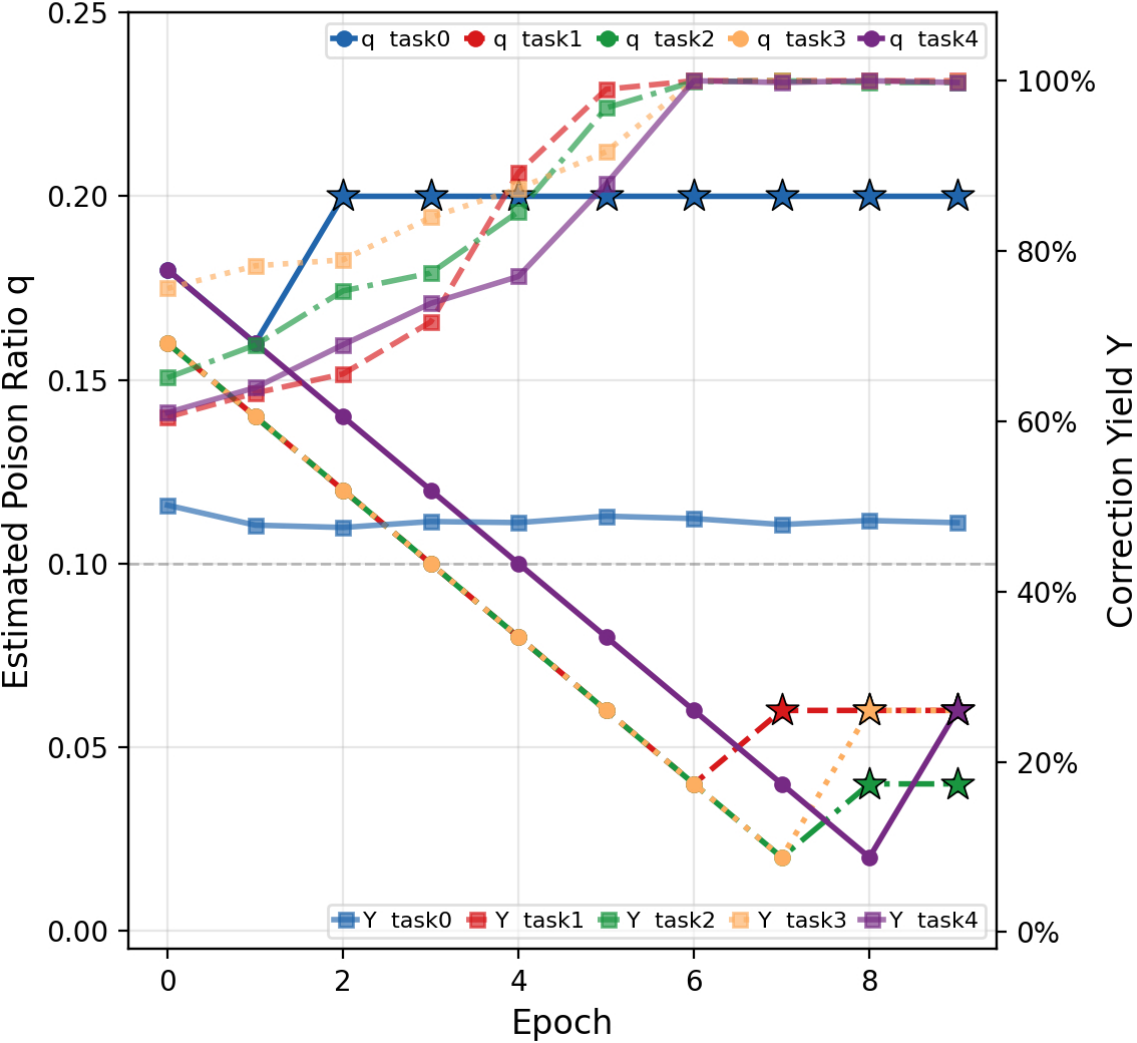}
    \end{minipage}\hfill
    \begin{minipage}[c]{0.30\textwidth}
        \centering
        \includegraphics[width=\textwidth, height=4.3cm]{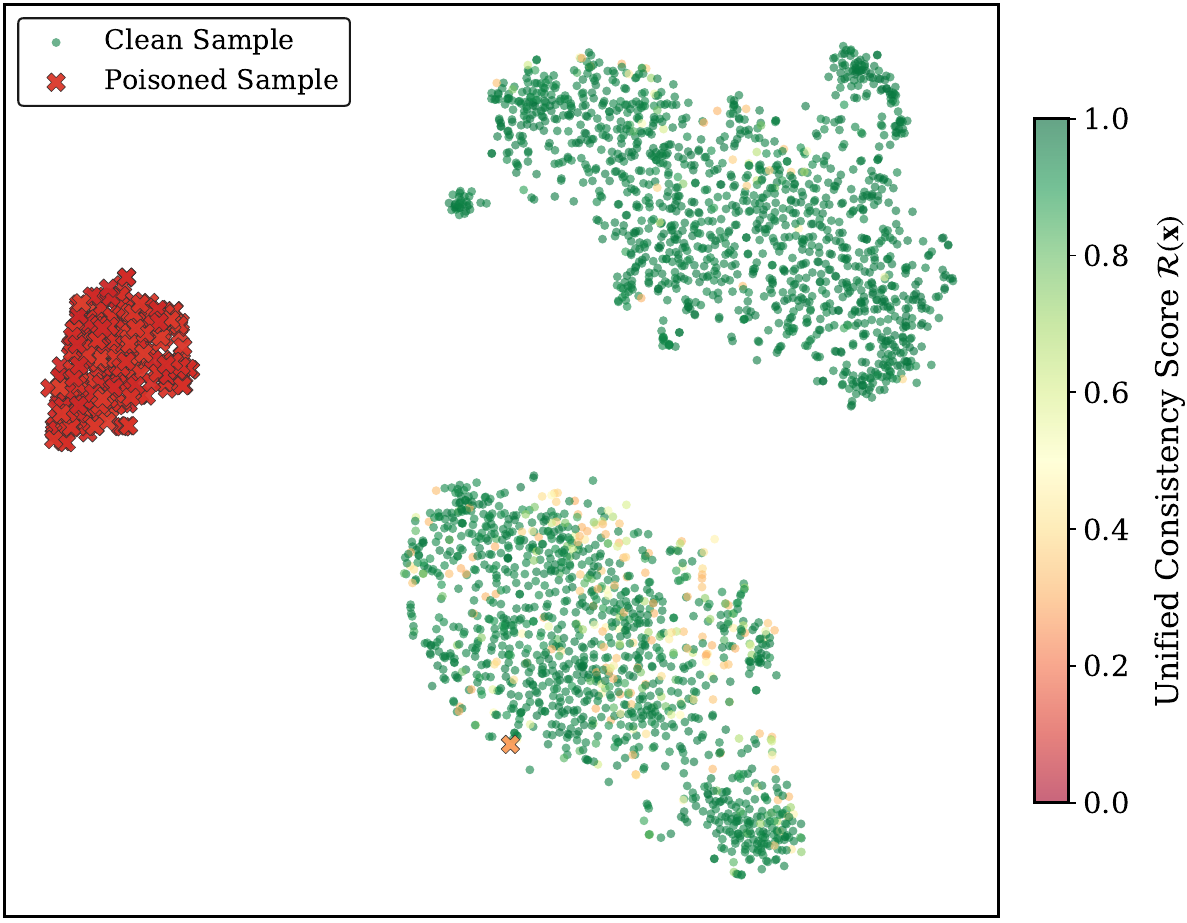}
    \end{minipage}\hfill
    \begin{minipage}[c]{0.29\textwidth}
        \centering
        \includegraphics[width=\textwidth, height=4.5cm]{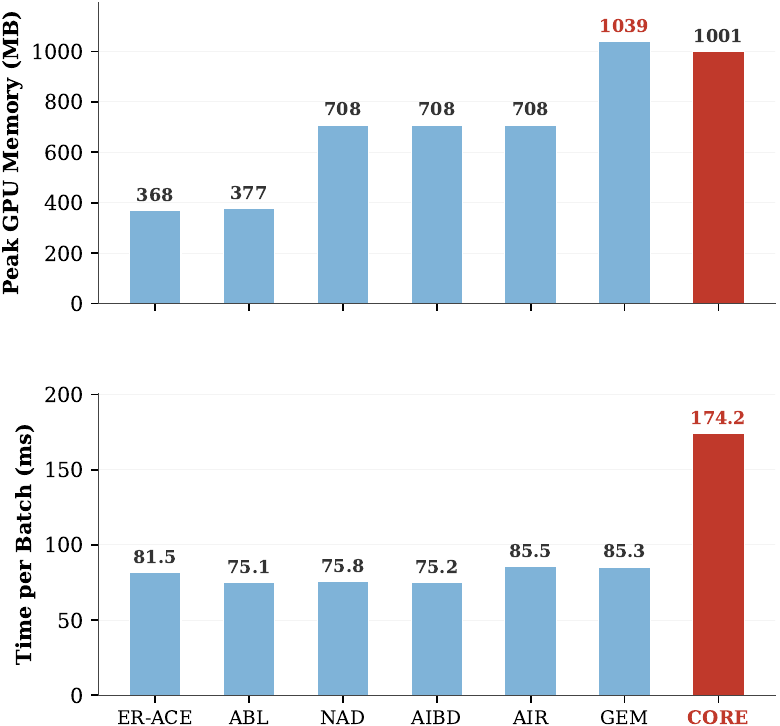}
    \end{minipage}

    \begin{minipage}[t]{0.36\textwidth}
        \centering
        \small (a) Dynamic Thresholding Trajectory
    \end{minipage}\hfill
    \begin{minipage}[t]{0.30\textwidth}
        \centering
        \small (b) Feature Space t-SNE
    \end{minipage}\hfill
    \begin{minipage}[t]{0.28\textwidth}
        \centering
        \small (c) Computational Overhead
    \end{minipage}
    
    \caption{(a) Trajectory of the adaptive poisoned-sample partition, showing that the reference quantile parameter $q$ stabilizes as the correction acceptance yield $Y$ ($s_e^\star$) plateaus (marked by stars). (b) t-SNE visualization of Task 4 features extracted by the Proxy Expert. The color gradient indicates the Unified Consistency Score $R(\mathbf{x})$, with the adaptive threshold automatically set at $\mathcal{R}_e = 0.284$. (c) Computational efficiency comparison across methods, illustrating CORE's runtime and memory trade-offs.}
\label{fig:comprehensive_analysis}
\end{figure*}

\subsection{Feedback-Driven Adaptive Poisoned-Sample Partition}

Because the distribution of consistency scores varies with task difficulty and contamination level, we use a reference quantile to establish a task-dependent boundary. Let $\mathbf{R}_i$ denote the sorted scores from a reference scan of $\mathcal{D}_i$. Starting from $q_1=0.20$, the raw boundary is the order statistic of $\mathbf{R}_i$ at index $q_e N_i$; the resulting threshold $\mathcal{R}_e$ is clipped in the implementation. Samples scoring below $\mathcal{R}_e$ form the suspicious subset $\widehat{\mathcal{D}}_i^{(e)}$, while the remainder form the candidate clean subset $\widetilde{\mathcal{D}}_i^{(e)}$. Note that the reference quantile is not identical to the actual flagged fraction due to clipping, score ties, and differences between reference-scan and training-time evaluations.

The feedback signal is the \emph{correction acceptance yield} $s_e^\star$ (plotted as yield $Y$ in Fig.~\ref{fig:comprehensive_analysis}(a)), defined as
\begin{equation}
 s_e^\star=\frac{s'_e}{|\widehat{\mathcal{D}}_i^{(e)}|},\label{eq:successRate}
\end{equation}
where $s'_e$ counts the accepted pseudo-label changes among the suspicious samples evaluated in epoch $e$. This signal relies solely on observed labels and proxy predictions, reserving ground-truth semantic labels and poison identities exclusively for retrospective evaluation. When no correction is attempted, feedback is skipped.

The adaptive search decreases the reference quantile in steps of $\Delta_q=0.02$ down to a floor of $q_{\min}=0.02$:
\begin{equation}
 q_{e+1}=\max(q_{\min},q_e-\Delta_q),\label{eq:threshold}
\end{equation}
whenever the feedback update is triggered. Under the reference schedule, a low-yield condition ($s_e^\star<0.05$) triggers adjustment; the procedure records the quantile achieving the highest observed acceptance yield and locks the boundary according to the observed yield trajectory. This serves as an empirical feedback heuristic rather than an exact estimator of the true poison rate; neither a yield plateau nor a high acceptance yield certifies successful purification.

\subsection{Counterfactual Voting-based Sample Correction}

To mitigate the effect of corrupted labels, we apply a counterfactual-consistency-based pseudo-label correction strategy to suspicious samples. Because this module directly reuses the four perturbed predictions already computed during CCCD evaluation, it incurs no additional forward passes for voting.

For each suspicious sample $\mathbf{x}\in\widehat{\mathcal{D}}_i$ with observed label $\mathbf{y}$, the proxy expert provides four predictive distributions $p^c, p^r, p^b$, and $p^m$. Extracting the predicted class from each distribution forms the voting set:
\begin{equation}
\begin{aligned}
F_{\mathrm{vote}}(\mathbf{x}) = \bigl\{&F_{\mathrm{pre}}(E'_i,\mathbf{x}^c), F_{\mathrm{pre}}(E'_i,\mathbf{x}^r), \\
&F_{\mathrm{pre}}(E'_i,\mathbf{x}^b), F_{\mathrm{pre}}(E'_i,\mathbf{x}^m)\bigr\}.
\end{aligned}
\end{equation}
The corresponding maximum prediction confidence scores are collected as
\begin{equation}
\begin{aligned}
F_{\mathrm{con}}(\mathbf{x}) = \bigl\{&F'_{\mathrm{con}}(E'_i, \mathbf{x}^c), F'_{\mathrm{con}}(E'_i, \mathbf{x}^r), \\
&F'_{\mathrm{con}}(E'_i, \mathbf{x}^b), F'_{\mathrm{con}}(E'_i, \mathbf{x}^m)\bigr\},
\end{aligned}
\end{equation}
where $F'_{\mathrm{con}}(E'_i, \mathbf{x}^k) = \max_j \bigl\{ F_{\widetilde{\phi}^c_i}(F_{\widetilde{\phi}^f_i}(F_{\theta}(\mathbf{x}^k)))[j] \bigr\}$ extracts the maximum confidence for variant $k \in \{c, r, b, m\}$. To avoid introducing unstable pseudo-labels, we adopt an epoch-dependent confidence threshold $\tau_e = 0.30 + 0.20 \times \min(1.0, \frac{e}{T'})$. We first test the corner-masked prediction: if it differs from $\mathbf{y}$ and its confidence $c^c = F'_{\mathrm{con}}(E'_i, \mathbf{x}^c)$ exceeds $\tau_e$, it is accepted without requiring a minimum vote count, with soft weight $w=c^c(0.7+0.1N_{\mathrm{supp}})$, where $N_{\mathrm{supp}}$ counts the other supporting branches. Otherwise, we evaluate the majority-voted class $\mathbf{y}'$ supported by $N'$ votes with average confidence $\bar{C}$. In this fallback stage, a relabeling is accepted if $\mathbf{y}'\ne\mathbf{y}$ and either $N'\ge 3$ with $\bar{C}\ge\tau_e-0.10$, or $N'=2$ with $\bar{C}\ge\tau_e$. Under fallback voting, the soft weight $w$ is assigned as
\begin{equation}
w=
\begin{cases}
1.0 \times \bar{C}, & \text{if } N'=4,\\
0.8 \times \bar{C}, & \text{if } N'=3,\\
0.5 \times \bar{C}, & \text{if } N'=2.
\end{cases}
\label{eq:weight}
\end{equation}
If neither stage meets these criteria, the sample is deemed uncorrectable and discarded. The accepted samples form the corrected subset $\mathcal{P}_i$ derived from $\widehat{\mathcal{D}}_i$.

\noindent
\textbf{Optimizing the Robust Expert.} Once sample correction is complete, we optimize the target expert $E_i$ on both the candidate clean subset $\widetilde{\mathcal{D}}_i$ and the corrected subset $\mathcal{P}_i$:
\begin{equation}
\begin{aligned}
\mathcal{L}_{\mathrm{total}} &= - \frac{1}{b} \sum_{t=1}^{b} \biggl\{ w_t \sum_{j=1}^{|\mathcal{Y}|} \mathbf{y}_t[j] \\
&\quad \cdot \log F_{\phi^c_i}\bigl(F_{\phi^f_i}(F_{\theta}(\mathbf{x}_t))\bigr)[j] \biggr\},
\end{aligned}
\end{equation}
where $b$ is the mini-batch size, $w_t$ is the sample weight for $\mathbf{x}_t$, and $\mathbf{y}_t[j]$ denotes the $j$-th component of the one-hot target label $\mathbf{y}_t$. We set $w_t = 1$ for $\mathbf{x}_t \in \widetilde{\mathcal{D}}_i$, and use the corner-priority weight or Eq.~\eqref{eq:weight} for $\mathbf{x}_t \in \mathcal{P}_i$. Upon task completion, the proxy expert $E'_i$ is discarded to eliminate parameter overhead.

\subsection{Task-Agnostic Inference}
\label{subsec:routing}
For online prototype routing, class prototypes $\mathbf{S}^i_j$ are computed from target-expert features of retained samples assigned to class $j$ at the end of task $T_i$. At inference, no ground-truth task identity is provided. Let $\mathbf{S}^i_{\mathbf{x}}$ be the feature produced by expert $E_i$ for a test input $\mathbf{x}$. The prototype distance rule selects expert $i^\star$ via
\begin{equation}
 i^\star=\arg\min_{1\le i\le K}\;\min_{1\le j\le C_i}
 d_2(\mathbf{S}^i_j,\mathbf{S}^i_{\mathbf{x}}),
 \label{eq:routing}
\end{equation}
where $C_i$ is the number of classes in task $i$, $d_2(\mathbf{S}^i_j,\mathbf{S}^i_{\mathbf{x}})=\|\mathbf{S}^i_j-\mathbf{S}^i_{\mathbf{x}}\|_2$ denotes the Euclidean ($\ell_2$) distance, and the selected expert's classifier head produces the final prediction. We explicitly distinguish this task-wise online prototype preparation from post-hoc learned routing, which revisits historical images to fit a router after all tasks complete (relaxing strict exemplar-free constraints while still omitting test-time task IDs). We do not assume that the main benchmark operates under the strict online routing protocol; Section~\ref{subsec:routing_audit} evaluates both protocols separately.

\subsection{Training Procedure}
Algorithm~\ref{alg:core} summarizes the two-phase task-wise training and online prototype preparation. The proxy expert is used solely for reliability estimation and is discarded prior to deployment.
\begin{algorithm}[t]
\caption{Task-wise expert training and online prototype preparation}
\label{alg:core}
\begin{algorithmic}[1]
\REQUIRE Task datasets $\{\mathcal{D}_i\}_{i=1}^{K}$, frozen backbone $F_\theta$
\FOR{$i=1,\ldots,K$}
\STATE Initialize target $E_i$ and proxy $E'_i$; train proxy $E'_i$ on $\mathcal{D}_i$.
\STATE Initialize quantile parameter $q_1$.
\FOR{each target-training epoch $e$}
\STATE Compute consistency scores $R(\mathbf{x})$ with $\alpha_e$ and partition samples using $\mathcal{R}_e$; reuse counterfactual predictions to construct $\mathcal{P}_i^{(e)}$ and sample weights.
\STATE Update target expert $E_i$ on $\widetilde{\mathcal{D}}_i^{(e)}\cup\mathcal{P}_i^{(e)}$.
\STATE If corrections are attempted, compute acceptance yield $s_e^\star$; apply Eq.~\eqref{eq:threshold} when triggered and retain the best observed quantile.
\ENDFOR
\STATE Compute class prototypes and retain target $E_i$; discard proxy $E'_i$.
\ENDFOR
\end{algorithmic}
\end{algorithm}
\section{Analysis of the Defense Mechanism}
\label{sec:theory}
We analyze the conditions under which consistency scores separate poisoned and clean samples, characterize the convergence properties of the feedback update, and clarify the scope of architectural parameter isolation. These results provide conditional analytical insights rather than universal security guarantees.

\subsection{Conditional Score Separability}
Let $D(\mathbf{x})=\max_{k\in\{c,r,b,m\}}\mathrm{JS}(p,p^k)$ and let $I(\mathbf{x})$ denote the corner prediction-flip indicator. The probability consistency score is $R_{\mathrm{prob}}(\mathbf{x})=[1-D(\mathbf{x})-\lambda_{\mathrm{flip}}I(\mathbf{x})]_0^1$, where $[\cdot]_0^1$ denotes clipping to $[0,1]$. Suppose a clean input $\mathbf{x}_c$ satisfies $R_{\mathrm{feat}}(\mathbf{x}_c)\ge 1-a$, $D(\mathbf{x}_c)\le b$, and $I(\mathbf{x}_c)=0$, while a poisoned input $\mathbf{x}_p$ satisfies $R_{\mathrm{feat}}(\mathbf{x}_p)\le 1-u$, $D(\mathbf{x}_p)\ge v$, and $I(\mathbf{x}_p)\ge h$, with $a,u,b,v\in[0,1]$ and $h\in\{0,1\}$.
\begin{proposition}[Conditional consistency gap]
\label{prop:gap}
Under the preceding assumptions, the unified consistency score gap satisfies
\begin{equation}
\begin{aligned}
&R(\mathbf{x}_c)-R(\mathbf{x}_p)\ge {}\alpha_e(u-a)\\
&+(1-\alpha_e)\bigl\{1-b-[1-v-\lambda_{\mathrm{flip}}h]_0^1\bigr\}.
\end{aligned}
\end{equation}
Whenever the right-hand side is strictly positive, the two inputs are ordered correctly by $R(\cdot)$.
\end{proposition}
\begin{IEEEproof}
For the clean input, $R_{\mathrm{prob}}(\mathbf{x}_c)\ge 1-b$. For the poisoned input, monotonicity of clipping yields $R_{\mathrm{prob}}(\mathbf{x}_p)\le[1-v-\lambda_{\mathrm{flip}}h]_0^1$. Substituting these bounds and the assumed feature-score bounds into the unified score yields the stated inequality.
\end{IEEEproof}
These conditions translate semantic stability and trigger sensitivity directly into the implemented score components. Employing multiple complementary perturbations increases the likelihood that at least one branch exposes trigger instability, while combining feature and probability scores mitigates cases where benign semantic variation lowers $R_{\mathrm{feat}}$ alone.

\subsection{Feedback Update and Correction Reliability}
Whenever the update in Eq.~\eqref{eq:threshold} is triggered, the quantile parameter decreases by at most $\Delta_q$ while remaining bounded below by $q_{\min}$. Starting from $q_1\ge q_{\min}$, at most $\lceil(q_1-q_{\min})/\Delta_q\rceil$ strict decreases can occur, ensuring finite termination of the downward search before locking. However, a plateau in acceptance yield does not strictly guarantee identification of the true poison ratio: if correction succeeds on only a subset of poisoned samples or mislabels benign samples, observed yield can diverge from detection precision.

The correction module leverages voting consensus and prediction confidence as empirical reliability proxies without requiring statistical independence across counterfactual branches. To illustrate the role of soft weights, consider a corrected set $\mathcal{P}_i$ of size $M$ containing $M_{\mathrm{err}}$ incorrect pseudo-labels. If the per-sample loss is bounded by $L_{\max}$, the absolute difference between the weighted empirical risks evaluated under recovered versus ground-truth labels is bounded by
\begin{equation}
 \frac{L_{\max}}{M}\sum_{t\,\text{incorrect}}w_t,
\end{equation}
which follows directly from the triangle inequality and bounded-loss assumption. Down-weighting uncertain corrections thus limits their risk contribution under bounded loss, though confidence weights are not assumed to be calibrated.

\begin{figure*}[t]
    \centering
    \includegraphics[width=0.96\textwidth]{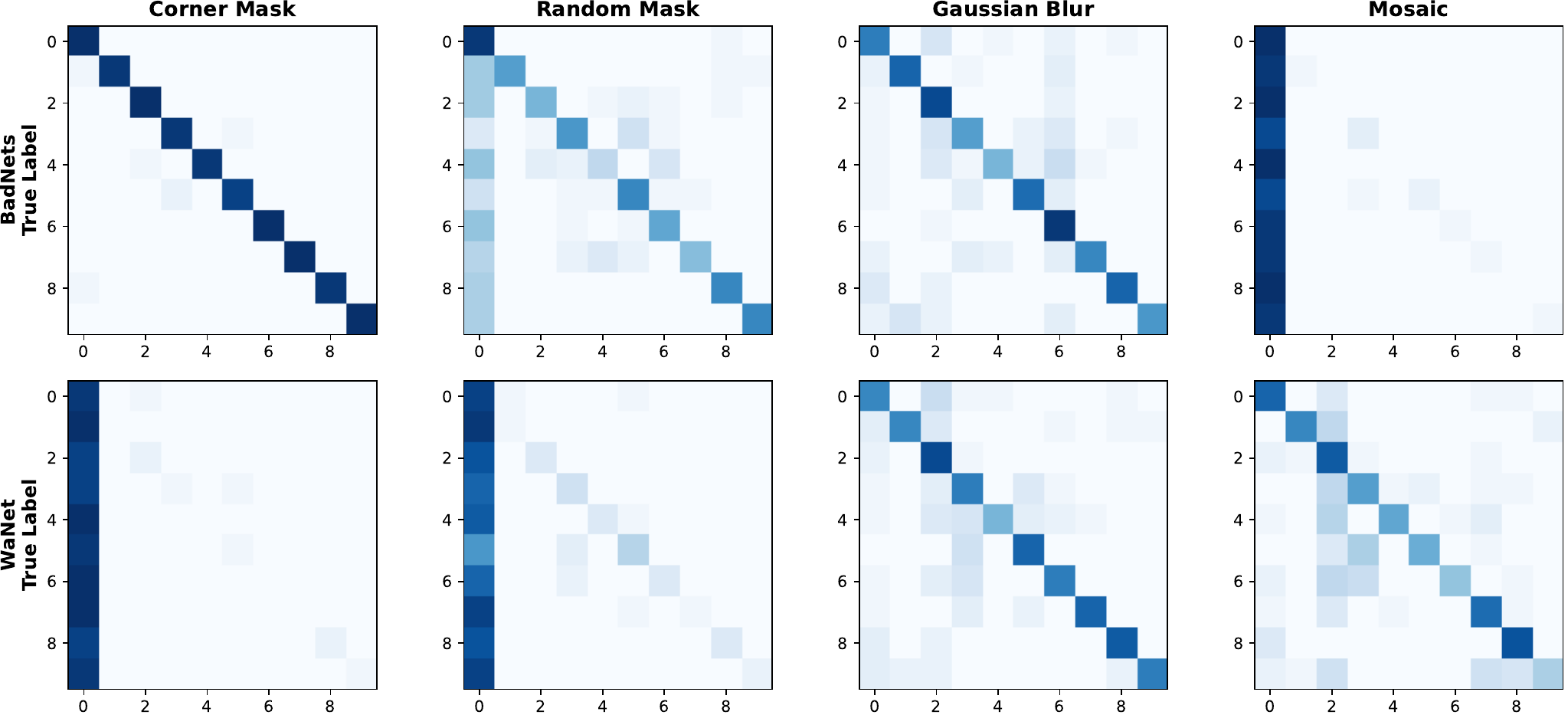}
    
    \caption{Representative counterfactual response matrices for BadNets and WaNet.}
    \label{fig:extended_conf_matrix_1}
\end{figure*}

\vspace{-10pt}
\subsection{Task-Wise Parameter Isolation}
\begin{proposition}[Isolation of expert updates]
\label{prop:isolation}
If the shared backbone is frozen, the parameters of each expert are initialized independently of other tasks' data, and both training and prototype preparation use only the corresponding task dataset, then modifying $\mathcal{D}_i$ does not alter the learned parameters or stored prototypes of expert $E_j$ for $j\ne i$ (with task $j$'s initialization and training randomness fixed).
\end{proposition}
\begin{IEEEproof}
The optimization of $E_j$ depends solely on $\mathcal{D}_j$, its dedicated proxy $E'_j$, and the frozen backbone $F_\theta$. Neither its parameter updates nor its prototype statistics have functional dependence on $\mathcal{D}_i$ under the stated conditions.
\end{IEEEproof}
Proposition~\ref{prop:isolation} eliminates direct parameter-update and replay-buffer pathways for cross-task backdoor propagation. Because indirect errors can still arise within an affected expert or via shared inference routing, we evaluate end-to-end propagation empirically in Section~\ref{subsec:propagation}.

\begin{figure*}[t]
    \centering
    \includegraphics[width=\textwidth]{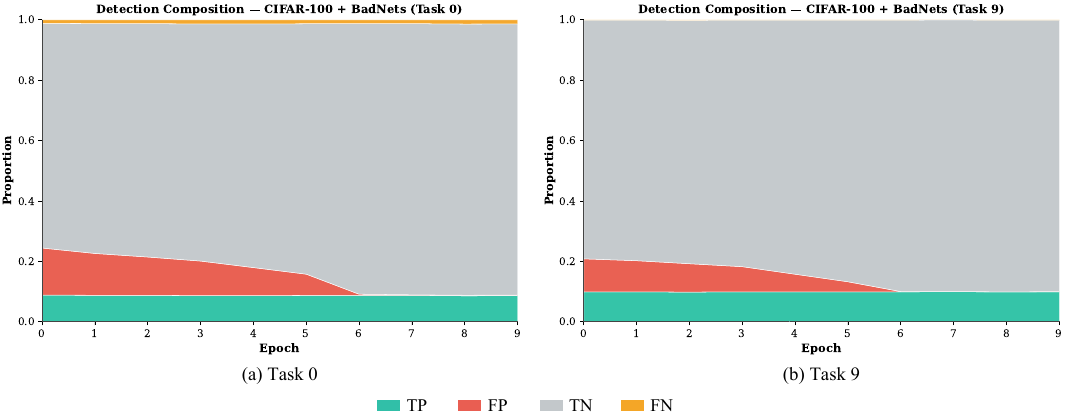}
    \caption{Detection composition (proportion of TP, FP, TN, and FN) over epochs on Split CIFAR-100 under BadNets (using 0-based task indexing, corresponding to $T_1$ and $T_{10}$ in the 1-based sequence notation). (a) Dynamics during the initial Task 0. (b) Dynamics during the final Task 9. The false-positive region diminishes over epochs while true positives remain stable.}
\label{fig:detection_composition}
\end{figure*}

\vspace{-10pt}
\section{Experiments}
\label{sec:experiments}
\subsection{Experimental Protocol}
\label{subsec:settings}

\noindent
\textbf{Datasets and threat model.} We evaluate on Split CIFAR-10~\cite{CIFAR10} (five tasks with two classes each), Split CIFAR-100~\cite{CIFAR10} (ten tasks with ten classes each), and Split Tiny-ImageNet~\cite{tiny} (ten tasks with twenty classes each). Training and testing follow the same non-overlapping task partitions. All images are resized to $224\times224$ using bicubic interpolation for ViT. In the main experiments, $5\%$ of each incoming task's training samples are poisoned. We evaluate BadNets~\cite{badnets}, WaNet~\cite{wanet}, LTB~\cite{ltb}, and CBACL~\cite{cbacl}. The defender is not given the poison ratio, trigger, target class, or a separate trusted clean set. The threat model assumes that the adversary has no access to the victim model's internal parameters, gradients, or defense transforms.

\begin{table}[t]
\caption{Additive ablation study of CORE components on Split CIFAR-10 (separate ablation protocol). Results report CA (\%) and ASR (\%); best values are in \textbf{bold}.}
\label{tab:macro_ablation}
\centering
\footnotesize
\renewcommand{\arraystretch}{0.9}
\setlength{\tabcolsep}{4pt}
\begin{tabular*}{\columnwidth}{@{\extracolsep{\fill}}l c c c c@{}}
\toprule
\multirow{2}{*}{\textbf{Method Variants}} & \multicolumn{2}{c}{\textbf{BadNets}} & \multicolumn{2}{c}{\textbf{WaNet}} \\
\cmidrule(lr){2-3} \cmidrule(lr){4-5}
 & CA ($\uparrow$) & ASR ($\downarrow$) & CA ($\uparrow$) & ASR ($\downarrow$) \\
\midrule
Baseline (Shared LoRA)  & 49.07 & 97.24 & 54.84 & 33.29 \\
+ Dynamic Experts       & 98.03 & 48.19 & 95.71 & 4.40  \\
+ CCCD                  & 97.88 & \textbf{0.00}  & 94.93 & 0.98  \\
+ Label Correction      & 99.29 & 0.09  & \textbf{96.22} & 0.18  \\
\midrule
\textbf{CORE (Full Model)} & \textbf{99.33} & \textbf{0.00} & 95.17 & \textbf{0.08} \\
\bottomrule
\end{tabular*}
\end{table}

\noindent
\textbf{Model and optimization.} CORE uses a frozen pretrained ViT-Base-Patch16-224 backbone, task-specific LoRA adapters in the query and value projections, and linear classification heads. The LoRA rank is $r=8$ with scaling factor $16$. Experiments use PyTorch on a single NVIDIA RTX 3090 (24 GB) with batch size 32; in the reference CORE configuration, proxy experts train with SGD (learning rate $0.01$, momentum $0.9$, starting at $5$ epochs per task) and target experts train for $10$ epochs per task, with main benchmark entries reporting mean $\pm$ standard deviation over three random seeds (unless noted otherwise in protocol-specific audits). Replay-based methods use a buffer of 500 exemplars. The CCCD perturbation magnitudes, mixing schedule, and voting settings are specified in Section~\ref{sec:methodology}.

\noindent
\textbf{Baselines.} The main table includes GEM~\cite{gem}, ER-ACE~\cite{er_ace}, AIR~\cite{air}, SAM-FT~\cite{samft}, ABL~\cite{abl}, NAD~\cite{nad}, and AIBD~\cite{aibd}. Static defenses are augmented with DER++ replay~\cite{derpp} to mitigate forgetting, combining the current-batch defense loss and memory-batch replay loss as
\begin{equation}
\mathcal{L}_{\mathrm{baseline}}=\mathcal{L}_{\mathrm{defense}}(\mathcal{B}_{\mathrm{cur}})+\beta\mathcal{L}_{\mathrm{replay}}(\mathcal{B}_{\mathrm{mem}}).
\end{equation}
We additionally compare LoRA-only and LoRA-based ABL variants under the same backbone in Section~\ref{subsec:lora_controls}. The main benchmark serves as a system-level comparison rather than a fully matched backbone, initialization, replay, data-access, and tuning-budget study; the separate 200-sample diagnostic replay study in Table~\ref{tab:offline_cl} is reported independently of the 500-exemplar main benchmark.

\noindent
\textbf{Metrics.} Clean accuracy (CA) is the mean of task-wise clean test accuracies, $\mathrm{CA}=K^{-1}\sum_{i=1}^K A_i$. Attack success rate (ASR) is the proportion of triggered test samples classified as the attack target. We also report true positive rate (TPR) and false positive rate (FPR) of poisoned-sample detection. Higher CA and TPR and lower ASR and FPR are preferred. In the additional audit, detection precision is the fraction of flagged examples that are poisoned, recall is the fraction of poisoned examples flagged, and correction accuracy is the fraction of accepted changes matching the original semantic label. These audit metrics require ground truth only for evaluation.

\begin{table*}[t!]
\caption{Comparison of CORE against PEFT-based baselines using the same LoRA architecture. All values are percentages; the same LoRA architecture is used in the three methods.}
\label{tab:lora_ablation}
\centering\footnotesize
\setlength{\tabcolsep}{4pt}
\begin{tabular*}{\textwidth}{@{\extracolsep{\fill}}l cccc cccc@{}}
\toprule
\multirow{3}{*}{\textbf{Method}} & \multicolumn{4}{c}{\textbf{Split CIFAR-10}} & \multicolumn{4}{c}{\textbf{Split CIFAR-100}} \\
\cmidrule(lr){2-5} \cmidrule(lr){6-9}
 & \multicolumn{2}{c}{BadNets} & \multicolumn{2}{c}{WaNet} & \multicolumn{2}{c}{BadNets} & \multicolumn{2}{c}{WaNet} \\
\cmidrule(lr){2-3} \cmidrule(lr){4-5} \cmidrule(lr){6-7} \cmidrule(lr){8-9}
 & CA ($\uparrow$) & ASR ($\downarrow$) & CA ($\uparrow$) & ASR ($\downarrow$) & CA ($\uparrow$) & ASR ($\downarrow$) & CA ($\uparrow$) & ASR ($\downarrow$) \\
\midrule
LoRA\_ABL  & 49.79 & 10.58 & 52.59 & 27.26 & 57.69 & 3.67 & 56.31 & 6.74 \\
LoRA\_FT   & 61.05 & 11.21 & 41.75 & 36.76 & 59.39 & 3.03 & 53.06 & 4.12 \\
\midrule
\textbf{CORE (Ours)} & \textbf{98.48} & \textbf{0.12} & \textbf{93.27} & \textbf{1.01} & \textbf{96.37} & \textbf{0.00} & \textbf{93.50} & \textbf{1.16} \\
\bottomrule
\end{tabular*}
\end{table*}

\subsection{Main Results}
Table~\ref{tab:results} reports the main system-level comparison. CORE achieves the lowest ASR across all twelve dataset--attack combinations, including $0.00\%$ under BadNets on CIFAR-100, $0.12\%$ on CIFAR-10, and no more than $0.15\%$ across BadNets, LTB, and CBACL on all three benchmarks. WaNet proves more challenging, yielding ASRs of $1.01\%$, $1.16\%$, and $3.57\%$ on the three datasets, respectively, whereas replay-based CL and adapted static defenses retain substantial residual ASR across most settings. In terms of utility, CORE achieves the highest CA in eleven of the twelve attacked settings—with GEM slightly higher on CIFAR-10 under WaNet ($93.80\%$ versus $93.27\%$)—and maintains over $90\%$ CA across every attacked benchmark, demonstrating a strong utility--security trade-off. Note that CORE's reported CIFAR-100 CA under BadNets ($96.37\%$) exceeds its clean-stream counterpart ($93.20\%$); without matched run provenance, this difference should not be interpreted causally or as a beneficial effect of poisoning. To isolate the roles of pretrained LoRA adaptation and inference routing beyond this system-level table, we present controlled within-architecture and routing analyses in Sections~\ref{subsec:lora_controls} and~\ref{subsec:routing_audit}.

\subsection{Ablation Studies}
\label{subsec:ablation_studies}

We conduct a macro-ablation study on Split CIFAR-10 using an additive design under BadNets and WaNet (Table~\ref{tab:macro_ablation}). Because this table comes from a separate ablation protocol distinct from the updated Split CIFAR-10 BadNets benchmark in Table~\ref{tab:results} and the online audit in Table~\ref{tab:routing_audit}, its absolute full-model entries differ from those protocols and should be interpreted relative to the intermediate rows within Table~\ref{tab:macro_ablation}.

\noindent \textbf{Baseline to Dynamic Experts.}
The shared-LoRA baseline suffers from severe catastrophic forgetting ($49.07\%$ CA) and backdoor memorization ($97.24\%$ ASR) under BadNets. Introducing \textit{Dynamic Experts} substantially alleviates forgetting ($98.03\%$ CA) yet still allows individual experts to memorize poisoned shortcuts ($48.19\%$ ASR).

\noindent \textbf{Effect of CCCD.}
Adding \textit{CCCD} reduces ASR sharply to $0.00\%$ (BadNets) and $0.98\%$ (WaNet), confirming effective poisoned-sample identification. Directly discarding flagged samples incurs a minor CA drop (e.g., $98.03\% \rightarrow 97.88\%$ under BadNets).

\noindent \textbf{Effect of Label Correction.}
Enabling \textit{Label Correction} increases CA from $97.88\%$ to $99.29\%$ (BadNets) and from $94.93\%$ to $96.22\%$ (WaNet), with ASRs of $0.09\%$ and $0.18\%$, respectively. As examined further in the matched online audit (Section~\ref{subsec:routing_audit}), these configuration-level gains reflect the benefit of recovering supervision when corrections are accurate rather than a universal advantage over discarding.

\noindent \textbf{End-to-End CORE.}
The full-model row replaces supplied test task IDs with task-agnostic routing, reaching $99.33\%$ CA and $0.00\%$ ASR under BadNets ($95.17\%$ CA and $0.08\%$ ASR under WaNet). Because this row introduces task-agnostic routing alongside the full configuration, its difference from the preceding row captures both routing and full-pipeline effects.

\noindent\textbf{Dynamics of Adaptive Partitioning.} 
Unlike fixed-threshold schemes, CORE adjusts its partition threshold through acceptance-yield feedback. As illustrated in Fig.~\ref{fig:comprehensive_analysis}(a), the reference quantile parameter $q$ decreases steadily as the correction acceptance yield $Y$ ($s_e^\star$) rises and plateaus, where the star markers indicate the locked boundary in the observed trajectory.

\noindent\textbf{Feature Space Representation.} 
Figure~\ref{fig:comprehensive_analysis}(b) presents the t-SNE visualization of Proxy Expert features on Task 4. Backdoor samples (crosses) separate cleanly from benign samples (circles), and the Unified Consistency Score $R(\mathbf{x})$ aligns closely with this structure. With the adaptive threshold ($\mathcal{R}_e=0.284$), CORE isolates the poisoned cluster with high TPR and low FPR on the illustrated task.

\subsection{Controlling for the LoRA Architecture}

\label{subsec:lora_controls}
To disentangle the contribution of sample purification from the architectural advantage of a frozen pretrained backbone, we evaluate two matched-architecture controls using the same LoRA structure as CORE: LoRA\_FT (task-specific fine-tuning without defense) and LoRA\_ABL (ABL integrated into the LoRA architecture). Table~\ref{tab:lora_ablation} summarizes the results on Split CIFAR-10 and Split CIFAR-100 under BadNets and WaNet. LoRA\_FT exhibits $36.76\%$ ASR and $41.75\%$ CA on CIFAR-10 under WaNet, while LoRA\_ABL still suffers $27.26\%$ ASR in the same setting. CORE improves both CA and ASR across all four settings, demonstrating that the purification pipeline contributes substantially beyond parameter-efficient LoRA isolation alone. While these within-architecture controls isolate the role of purification under a shared LoRA backbone, they do not eliminate all differences in data access, initialization, or tuning budget; broader architectural scope—including matched comparisons with recent prompt-based CL defenses—is discussed in Section~\ref{sec:discussion}.

\begin{figure}[!tb]
    \centering
    \includegraphics[width=\columnwidth]{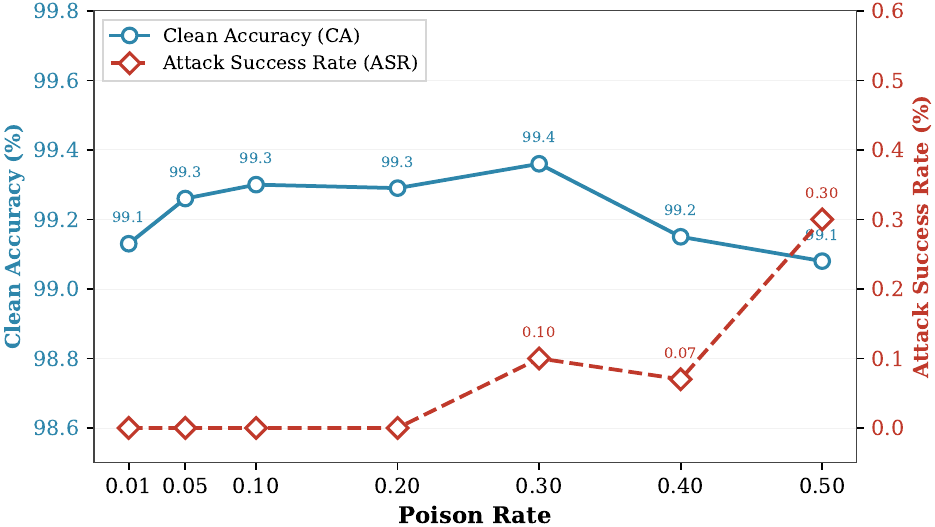} 
    \caption{Model performance (Clean Accuracy and Attack Success Rate) of CORE under varying poison rates (from 0.01 to 0.50).}
    \label{fig:poison_rate}
\end{figure}

\subsection{Routing and Correction Audit}
\label{subsec:routing_audit}
Table~\ref{tab:routing_audit} audits two task-agnostic routing protocols on Split CIFAR-10 under BadNets: a post-hoc learned router with historical-image access (three-seed mean over seeds 42--44, matching Table~\ref{tab:results}, where ASR is rounded to two decimal places as $0.12\%$) and a task-wise online prototype router without subsequent historical-image access (seed 42, $5\%$ poisoning). Both protocols operate without test-time task IDs, though the post-hoc and online entries stem from different seed counts and data-access settings and are therefore reported separately. Within the strict online protocol, discarding flagged samples achieves $97.10\%$ CA and $0.311\%$ ASR, compared with $97.02\%$ CA and $0.333\%$ ASR for CORE with label correction. Thus, while correction provides a mechanism for recovering supervision, this single-seed online audit indicates that it does not consistently outperform simple discarding when detection already isolates most poisoned samples.

\begin{table}[b]
\caption{BadNets routing audit on Split CIFAR-10 (\%). Online rows use seed 42 and 5\% poisoning; post-hoc CORE is the three-seed mean (seeds 42--44) with historical-image access.}
\label{tab:routing_audit}
\centering\footnotesize
\setlength{\tabcolsep}{4pt}
\begin{tabular*}{\columnwidth}{@{\extracolsep{\fill}}llrr@{}}\toprule
Method & Routing & CA & ASR\\\midrule
CORE & Post-hoc &98.48&0.115\\
CORE & Online &97.02&0.333\\
Discard & Online &97.10&0.311\\\bottomrule
\end{tabular*}
\end{table}

\begin{figure}[t]
    \centering
    \includegraphics[width=\columnwidth]{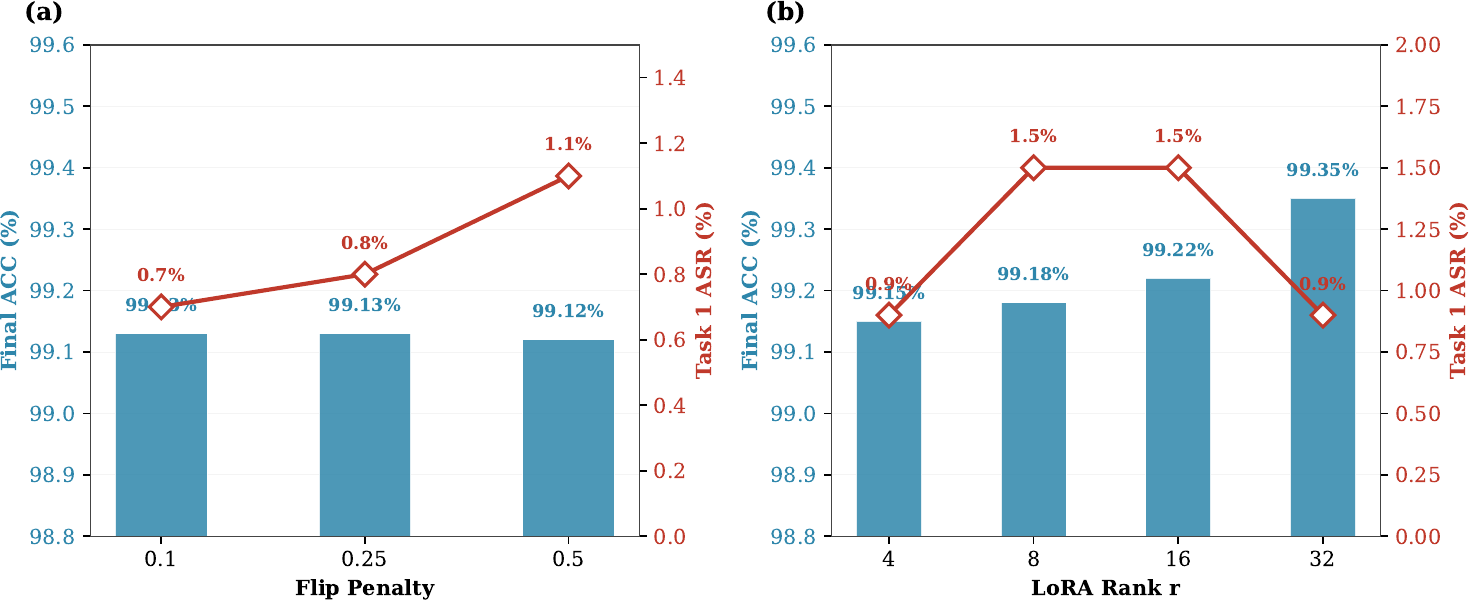}
    \caption{Hyperparameter sensitivity analysis on (a) Flip Penalty $\lambda_{\mathrm{flip}}$ and (b) LoRA Rank $r$. The model maintains high Clean Accuracy (left axis) and extremely low Task 1 ASR (right axis), with the final average ASR reaching $0.00\%$ across all configurations.}
    \label{fig:sensitivity}
\end{figure}

\subsection{Complementarity of Counterfactual Perturbations}
\label{subsec:interpretability}
We extend the motivating counterfactual analysis to eight attack patterns: BadNets, WaNet, Dynamic, Trojan, SIG, Blended, Checkerboard, and Spectral. Figure~\ref{fig:extended_conf_matrix_1} displays representative confusion matrices under the four counterfactual variants for BadNets and WaNet; the remaining six patterns exhibit consistent trends. In these experiments, spatial masking is particularly effective against localized triggers such as BadNets and Dynamic, whereas Gaussian blur and mosaic perturbations more effectively disrupt global or structurally distributed triggers, including SIG and WaNet. Restoration of the semantic diagonal reflects recovery of ground-truth class predictions, whereas concentration in the target column signals residual backdoor activation. These complementary response profiles motivate aggregating the maximum probability divergence and minimum feature similarity across all four variants rather than relying on any single perturbation. This observation reflects empirical complementarity rather than a proof of orthogonality or universal trigger coverage; individual branch-removal ablations and a zero-flip-penalty control are not separately isolated (the nonzero penalty sweep in Section~\ref{subsec:sensitivity} does not isolate the independent effect of the penalty).

\begin{figure*}[t]
    \centering
    \includegraphics[width=0.48\textwidth]{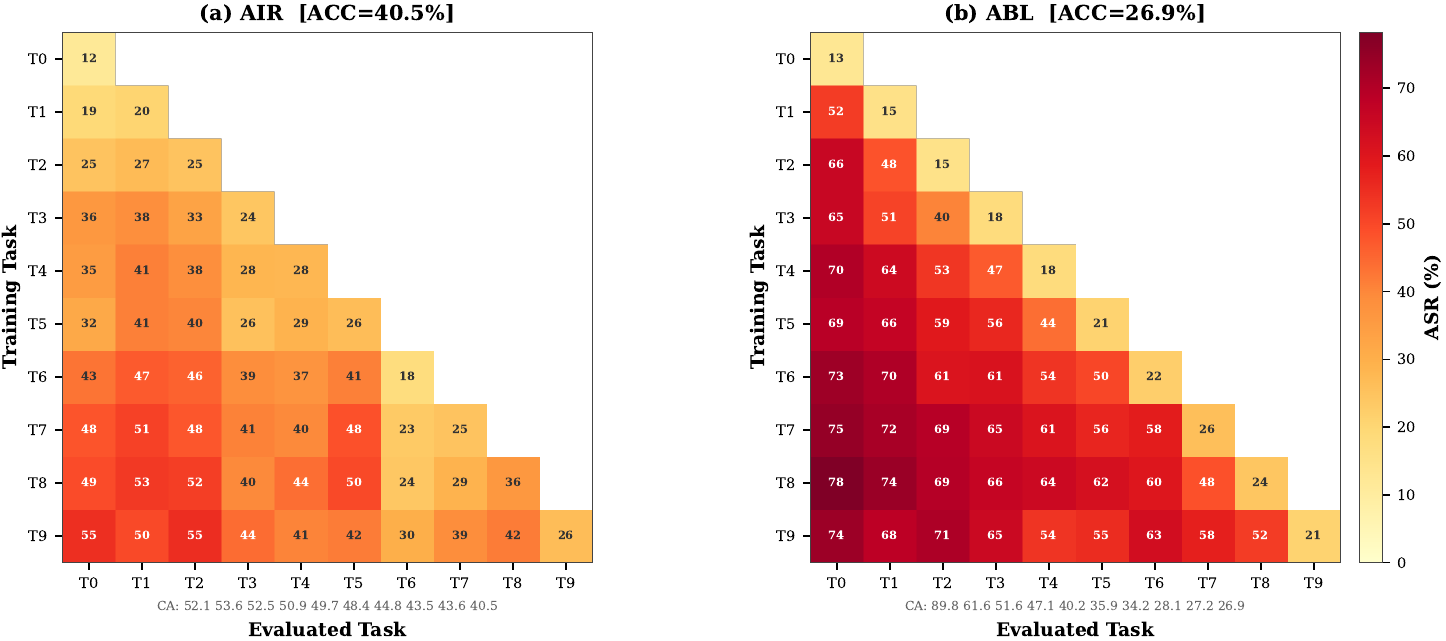}\hfill
    \includegraphics[width=0.48\textwidth]{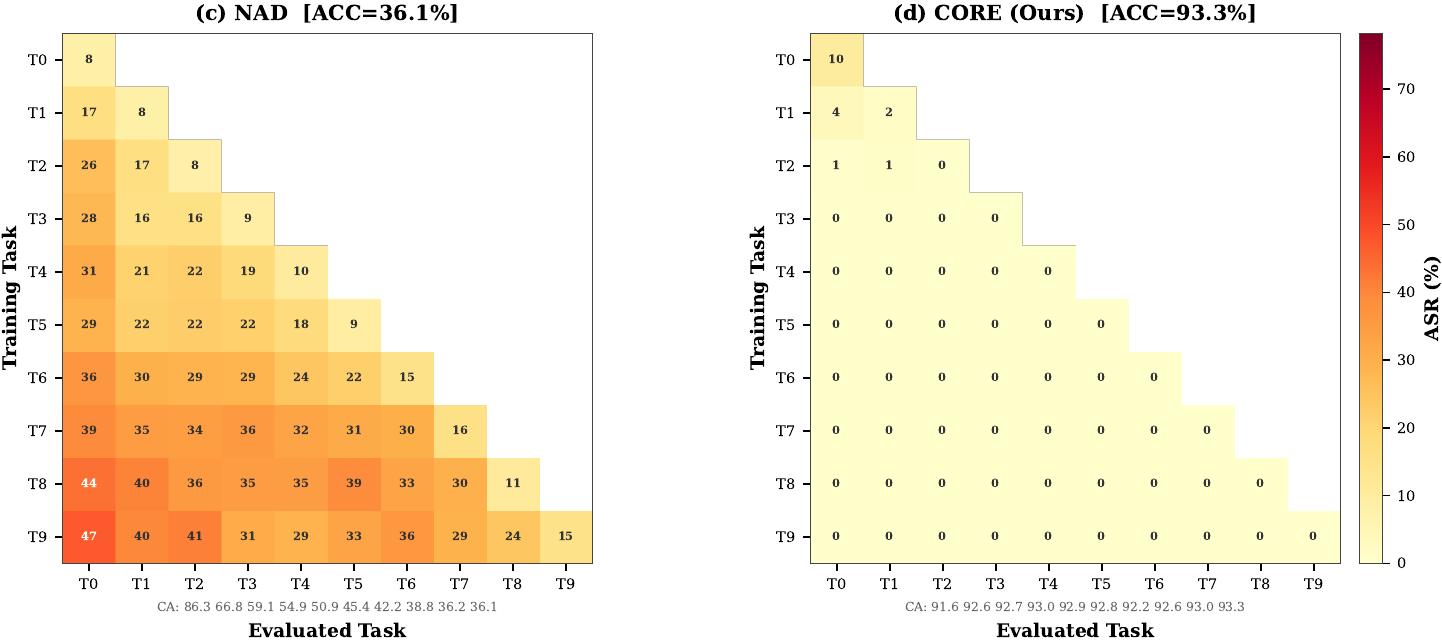}
    \caption{Heatmaps of cross-task backdoor propagation on Split CIFAR-100 under BadNets. The vertical axis represents the current training task, and the horizontal axis represents the evaluated task. Dark red indicates high ASR (severe infection), whereas pale yellow indicates zero ASR.}
    \label{fig:heatmap}
\end{figure*}

\subsection{Detection Purity and Isolation Quality}
\label{subsec:detection}
We trace the epoch-wise detection composition for the initial and final tasks of Split CIFAR-100 under BadNets. Figure~\ref{fig:detection_composition} shows high initial recall accompanied by early false positives, followed by progressive improvement in suspicious-set purity as false positives diminish by roughly epoch 6 across both tasks.

Table~\ref{tab:detection} summarizes detection quality across baselines. On CIFAR-10 under BadNets, CORE achieves $99.60\%$ TPR and $0.02\%$ FPR (offline comparison values are cited from AIBD~\cite{aibd} for reference rather than rerun under a continual protocol). On Split CIFAR-100, CORE retains $99.80\%$ TPR with an aggregate FPR of $11.89\%$, illustrating the trade-off between high poison recall and clean-sample retention in harder multi-class tasks. Note that the aggregate FPR in Table~\ref{tab:detection} and the epoch-wise trajectories in Fig.~\ref{fig:detection_composition} reflect distinct measurement protocols and are reported separately.

\begin{table}[t]
\caption{Reported detection quality (\%). Offline CIFAR-10 baseline values are cited from AIBD~\cite{aibd}.}
\label{tab:detection}

\centering\footnotesize
\setlength{\tabcolsep}{4pt}
\begin{tabular*}{\columnwidth}{@{\extracolsep{\fill}}llrr@{}}
\toprule Dataset & Method & TPR & FPR\\\midrule
CIFAR-10 & SCALE-UP &32.36&32.54\\
 & DBD &80.67&48.52\\
 & ABL &94.76&0.68\\
 & AIBD &96.66&1.40\\
 & CORE &99.60&0.02\\\midrule
Split CIFAR-100 & CORE &99.80&11.89\\\bottomrule
\end{tabular*}
\end{table}

\noindent\textbf{Feedback and Correction Audit.} Table~\ref{tab:feedback_audit} reports a dedicated audit under a separate prototype protocol, aggregating sample evaluations in the final training epoch of each task (distinct from Table~\ref{tab:detection}). At $5\%$ contamination, adaptive feedback increases precision by $0.57$ pp and reduces FPR by $0.21$ pp relative to a fixed quantile ($q=0.20$), while recall and correction accuracy decrease slightly by $0.20$ pp and $0.78$ pp—indicating a modest precision--recall trade-off rather than strict dominance. At $30\%$ contamination, the adaptive strategy reaches $99.32\%$ precision and $98.70\%$ correction accuracy. Conversely, on an entirely clean stream ($0\%$ contamination), the FPR is $8.35\%$ and all $212$ accepted relabelings are erroneous (recall is undefined), highlighting the limitation of acceptance yield as a reliability surrogate in uncontaminated tasks.

\begin{table}[b]
\caption{Separate detection and correction audit (\%). Prec., Rec., and Corr. denote detection precision, recall, and accepted-correction accuracy. N/A denotes undefined recall.}
\label{tab:feedback_audit}
\centering\footnotesize
\setlength{\tabcolsep}{4pt}
\begin{tabular*}{\columnwidth}{@{\extracolsep{\fill}}llrrrr@{}}\toprule
Poison & Strategy & Prec. & Rec. & FPR & Corr.\\\midrule
0\% & Adaptive &0.00&N/A&8.35&0.00\\
5\% & Adaptive &37.98&88.69&7.62&90.90\\
5\% & Fixed &37.41&88.89&7.83&91.68\\
30\% & Adaptive &99.32&89.31&0.26&98.70\\\bottomrule
\end{tabular*}
\end{table}

\subsection{Poisoning Rate and Hyperparameter Sensitivity}
\label{subsec:sensitivity}
On Split CIFAR-10 under BadNets, Fig.~\ref{fig:poison_rate} evaluates sensitivity across poisoning ratios from $1\%$ to $50\%$ under a separate sensitivity-sweep protocol. CA remains stable between $99.1\%$ and $99.4\%$, while ASR stays at $0.00\%$ from $1\%$ to $20\%$ and rises only to $0.30\%$ at $50\%$, indicating strong stability across wide contamination regimes under the tested protocol. Figure~\ref{fig:sensitivity} further examines the prediction-flip penalty $\lambda_{\mathrm{flip}}$ and LoRA rank $r$. Across $\lambda_{\mathrm{flip}}\in[0.1, 0.5]$, final CA consistently exceeds $99.1\%$ with $0.00\%$ final average ASR. Across ranks $r\in\{4,8,16,32\}$, even $r=4$ achieves $99.15\%$ CA, supporting our default choice of $r=8$ and confirming that CORE does not require a large adapter capacity.
\subsection{Cross-Task Backdoor Propagation}
\label{subsec:propagation}
We track ASR across a ten-task Split CIFAR-100 stream under BadNets. Figure~\ref{fig:heatmap} compares the task-by-task propagation of AIR, ABL, NAD, and CORE. Replay-based baselines exhibit persistent high ASRs across subsequent tasks (roughly $30\%$ to over $70\%$ in the plotted runs), with final CAs of $40.5\%$, $26.9\%$, and $36.1\%$, respectively. In contrast, CORE maintains substantially lower ASR below the diagonal and achieves $93.3\%$ final CA in this trajectory analysis (measured independently of Table~\ref{tab:results}'s aggregate results), confirming that independent expert updates combined with current-task purification substantially curb cross-task backdoor propagation.

\subsection{Computational Cost}
\label{subsec:cost}
Figure~\ref{fig:comprehensive_analysis}(c) summarizes the measured resource trade-offs. CORE requires $0.59$M trainable parameters per task compared with $0.41$M for the reported baseline configuration, with peak GPU memory of $1001$~MB (versus $1039$~MB for GEM) and $174.2$~ms per batch. The reported forward-FLOP metric is $12{,}665$M versus $16{,}848$M for the baseline; because counterfactual scoring performs multiple forward evaluations per sample, per-batch forward FLOPs should be distinguished from full training cost, as freezing the backbone reduces gradient computation without eliminating forward passes. In a separate prototype profiling run on an RTX 3090, single-image inference latency scales from $15.31$~ms at one task to $61.01$~ms at five tasks ($3.98\times$), while total parameter count grows modestly from $86.39$M to $88.76$M ($+2.74\%$), with a total recorded pipeline runtime of $22.37$~hours (including auditing and evaluation, excluding checkpoint saving). These measurements highlight the trade-off between lightweight per-task parameter growth and linear scaling of routing latency with task count.

\subsection{Heterogeneous Stream}
\label{subsec:heterogeneous}
In an additional ten-task stream alternating two-class CIFAR-10 and CIFAR-100 tasks under BadNets and Blended attacks, task-native-trigger macro averages reach $93.02\%$ CA / $0.205\%$ ASR without defense and $92.80\%$ CA / $0.190\%$ ASR with CORE. Both complete all ten tasks, whereas AIBD terminates after two tasks due to GPU memory exhaustion. While the low undefended ASR limits the incremental defense margin observable in this stream, the run confirms stable execution and memory scalability across heterogeneous tasks.

\FloatBarrier
\section{Discussion and Conclusion}
\label{sec:discussion}

\subsection{Limitations and Future Work}
Several methodological and empirical boundaries merit discussion. First, CCCD relies on benign semantic stability under perturbations and assumes that at least one counterfactual branch exposes trigger sensitivity; triggers specifically crafted to remain invariant across all four fixed transforms (e.g., non-corner localized or low-frequency global triggers) can degrade detection. Second, the acceptance-yield feedback is an empirical heuristic rather than an oracle poison-rate estimator: our audit in Table~\ref{tab:feedback_audit} reveals erroneous relabelings on clean ($0\%$) tasks, and the single-seed online comparison in Table~\ref{tab:routing_audit} does not establish a uniform advantage of label correction over discarding. Third, the main benchmark provides a system-level comparison rather than a fully matched backbone, initialization, replay, data-access, and tuning-budget study, and does not certify strict exemplar-free online routing across all settings; furthermore, dedicated clean-label backdoor evaluations, end-to-end adaptive poisoning pipelines, and matched comparisons with recent prompt-based continual learning defenses remain outside the current experimental scope. Finally, while per-task LoRA storage grows modestly, inference routing latency scales linearly with the number of tasks. Future work will address these gaps through stronger end-to-end adaptive evaluations, zero-contamination safeguards for adaptive thresholding, matched comparisons with modern PEFT-based CL methods, and sub-linear expert routing for long task horizons.

\vspace{-10pt}
\subsection{Conclusion}
We presented CORE, a unified framework for backdoor-resilient class-incremental continual learning without a trusted clean calibration set. By combining frozen pretrained representations and task-specific LoRA experts with Complementary Counterfactual Consistency Detection (CCCD), feedback-driven adaptive partitioning, and consistency-weighted label recovery, CORE decouples cross-task parameter updates while purifying incoming supervision. Across Split CIFAR-10, Split CIFAR-100, and Split Tiny-ImageNet under four continual and static backdoor protocols, CORE substantially reduces attack success rates while preserving high clean accuracy, supported by within-architecture LoRA controls, propagation heatmaps, and component-level audits.

\bibliographystyle{IEEEtran}
\bibliography{main}
\end{document}